%% file: main.tex
\PassOptionsToPackage{table}{xcolor}

\documentclass{article}
\ifdefined\pdfminorversion
\fi

\usepackage[T1]{fontenc}
\usepackage{iclr2027_conference,times}

\usepackage{amsmath}
\usepackage{amssymb}

\usepackage{enumitem}
\usepackage{pifont}
\usepackage{bbding}

\usepackage{graphicx}
\usepackage{booktabs}
\usepackage{multirow}
\usepackage{tabularx}
\usepackage{xcolor}
\usepackage{float}
\usepackage{placeins}

\definecolor{mygreen}{RGB}{233,247,234}

\definecolor{secondpink}{RGB}{252,238,241}

\newcommand{\second}[1]{%
    \cellcolor{secondpink}\underline{#1}%
}

\usepackage{url}
\usepackage{hyperref}

\hypersetup{
    hidelinks,
    pdfauthor={RenJie Shen, Weiming Wang, Yunfeng Fan, Jiahao He, Yuhao Shen, Songning Lai, Zhengkai Zhao, Rui Liu, Haozhao Wang},
    pdftitle={Splat in Place: Point-Pinned Gaussians for 3D Point Cloud Segmentation}
}

\graphicspath{{figures/}}

\title{Splat in Place: Point-Pinned Gaussians for\\3D Point Cloud Segmentation}

\author{%
  RenJie Shen$^{1,2,*}$ \quad Weiming Wang$^{1,*}$ \quad Yunfeng Fan$^{3,\dagger}$ \quad Jiahao He$^{4}$\\[2pt]
  \textbf{Yuhao Shen$^{5}$ \quad Songning Lai$^{6}$ \quad Zhengkai Zhao$^{4}$ \quad Rui Liu$^{7}$ \quad Haozhao Wang$^{8}$}\\[5pt]
  {\small $^{1}$Chuzhou University \quad $^{2}$University of Reading \quad $^{3}$Pengcheng Laboratory}\\
  {\small $^{4}$Nanjing University of Aeronautics and Astronautics \quad $^{5}$Zhejiang University}\\
  {\small $^{6}$The Hong Kong University of Science and Technology \quad $^{7}$Beijing Normal University}\\
  {\small $^{8}$Huazhong University of Science and Technology}\\[4pt]
  {\small $^{*}$Equal contribution. \qquad $^{\dagger}$Corresponding author: \href{mailto:fanyf@pcl.ac.cn}{\texttt{fanyf@pcl.ac.cn}}}%
}
\iclrfinalcopy

\begin{document}

\raggedbottom

\maketitle
\lhead{Accepted at ICLR 2027}

\begin{abstract}
\input{sections/00_abstract}
\end{abstract}

\input{sections/01_introduction}

\input{sections/02_related_work}

\input{sections/03_method}

\input{sections/04_experiments}

\input{sections/05_conclusion}

\input{sections/06_statements}

\FloatBarrier

\bibliography{references}
\bibliographystyle{iclr2027_conference}

\clearpage
\appendix

\input{sections/07_appendix}

\input{sections/08_gaussian_parameters}

\input{sections/09_visual_evidence}

\input{sections/10_reconstruction_time}

\input{sections/11_attribute_shuffling}

\end{document}

%% file: sections/00_abstract.tex
3D Gaussian Splatting (3DGS) provides rich geometric and appearance cues for point cloud segmentation. However, existing Gaussian-based methods rely on rendering-oriented primitives and establish point-Gaussian correspondence only after reconstruction, causing misaligned semantic evidence and limiting the use of Gaussian anisotropic support for neighborhood reasoning. To address these limitations, we introduce Splat In Place (SIP), a segmentation-oriented reconstruction framework that establishes point-Gaussian correspondence during reconstruction. SIP proposes Point Pinned Reconstruction, which initializes one Gaussian per point and preserves its identity, enabling direct access to point-aligned Gaussian attributes. Based on this representation, Joint Support Aggregation (JSA) exploits Gaussian support as a structural metric for adaptive neighbor aggregation, while Addressable Gaussian Recurrent Field (AGRF) further refines point features with Gaussian-aware relations. Experiments on ScanNet, S3DIS, and KITTI-360 demonstrate that SIP improves segmentation performance over existing methods, especially under sparse input conditions, validating the effectiveness of point-indexed Gaussian representations for 3D semantic understanding.

%% file: sections/01_introduction.tex
\section{Introduction}
\label{sec:introduction}

Point cloud segmentation assigns a semantic label to each 3D point and underpins a wide range of 3D applications, such as autonomous driving~\citep{ref36}, indoor scene parsing~\citep{ref35,ref34}, and robotic perception~\citep{deng2025best}.
Despite the steady progress, a point cloud offers only sparse geometric evidence, recording where surfaces are sampled but saying little about the local structure and appearance.
3D Gaussian Splatting (3DGS)~\citep{ref11} supplies precisely what a point lacks with a set of anisotropic Gaussian ellipsoids, each describing the spatial extent, orientation, and appearance of the region it covers.
Therefore, recent studies increasingly adopt 3DGS as a source of evidence for point cloud segmentation~\citep{ref1,ref2,ref4,ref29}.

\begin{figure*}[t]
    \centering
    \includegraphics[width=0.99\textwidth]{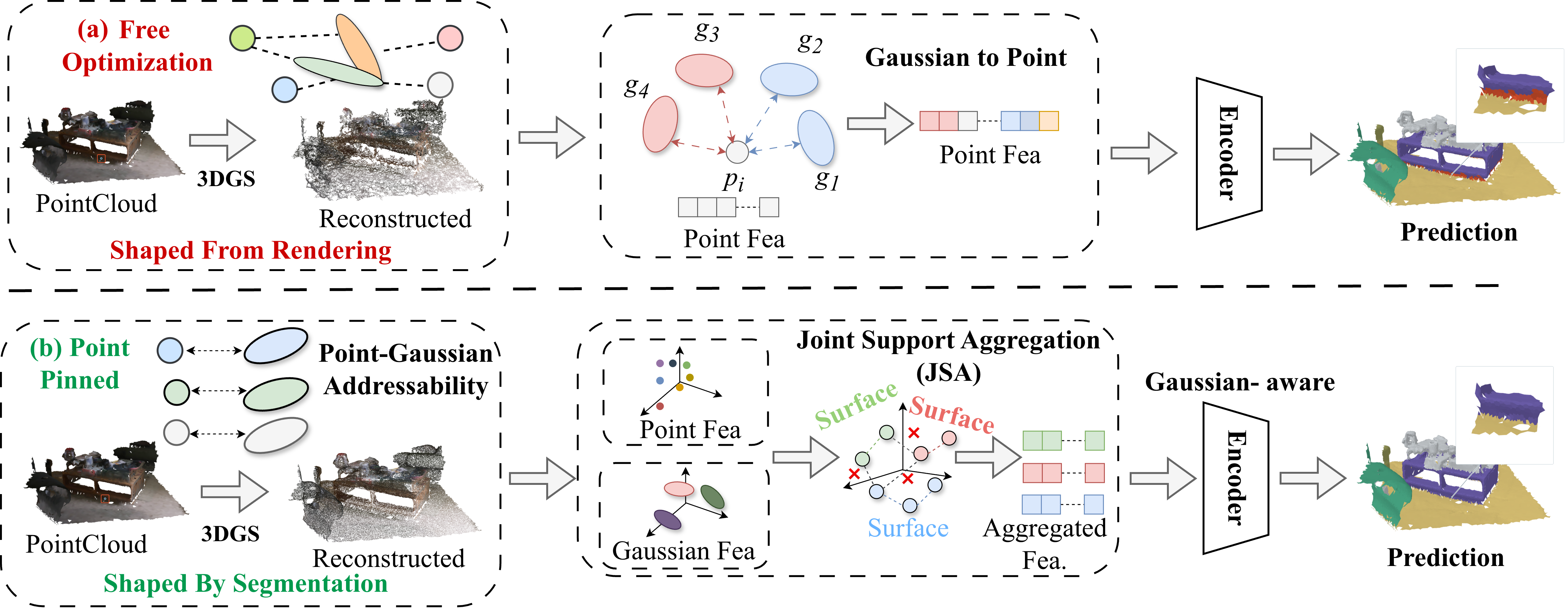}
    \caption{
    \textbf{From rendering-oriented reconstruction to point-pinned Gaussian
    representation for segmentation.}
    \textbf{(a)} Free Optimization shapes Gaussian primitives for rendering,
    while their correspondence to the original points must be recovered after
    reconstruction.
    \textbf{(b)} Point Pinned Reconstruction preserves the source identity of
    each Gaussian throughout reconstruction, thereby establishing
    Point Gaussian Addressability.
    The resulting point-indexed Gaussian representation provides directly
    accessible anisotropic support for subsequent segmentation
    reasoning.
    }
    \label{fig:motivation}
\end{figure*}

Applying 3DGS to segmentation requires connecting rendering primitives back to the points that receive labels. Photometric reconstruction can clone, split, prune, or displace Gaussians, leaving evidence indexed by primitives rather than by input points. Existing methods add 2D semantic cues to reconstructed primitives~\citep{ref7,ref8,ref9,ref3,ref10} or transfer Gaussian attributes to the original points~\citep{ref2,ref1}.
However, establishing the point-Gaussian relation outside reconstruction gives rise to two fundamental limitations, as illustrated in Figure~\ref{fig:motivation}.

\textbf{1) Ownership is estimated rather than known.} Rendering optimization leaves no record of which primitive arose from which point, so the relation between a point and its evidence can only be recovered after reconstruction. As shown in Figure~\ref{fig:motivation}(a), a single point can draw on primitives from two distinct structures at once.

\textbf{2) Anisotropic support is treated as a feature.} Once ownership has been assigned, the Gaussian attributes are combined with the point and enter the network as extra input channels. Specifically, a covariance describes the surface around a point rather than the point itself, so as a channel it changes what is computed for that point but never which neighbors it aggregates from. Nearby points from different surfaces may then contribute to the same aggregation, especially where sampling is sparse.

We argue that \textit{Gaussians optimized for rendering are not yet
Gaussians prepared for segmentation}. \textbf{Splat In Place (SIP)}
establishes the point Gaussian relation during reconstruction.
Point Pinned Reconstruction (PPR) initializes one Gaussian at each input
point and keeps its center and source index fixed while multiview images
fit the remaining attributes. Every point can then retrieve its Gaussian
by index, a property we call \textit{Point Gaussian Addressability}.
Point kNN supplies candidate neighbors. Joint Support Aggregation (JSA)
compares the Gaussian supports at both ends of each pair to estimate
whether the points lie on the same surface and weights their interaction
accordingly. After the backbone forms scene features, the Addressable
Gaussian Recurrent Field (AGRF) uses these relations to refine them.
Point labels train the network and Gaussian attributes.

The main contributions of this paper are as follows.
\begin{itemize}[label=\ding{71},leftmargin=*,align=left]
 \item We present \textbf{Splat In Place (SIP)}, which reconstructs Gaussians in place on the points to be labeled, so that every point owns exactly one indexed Gaussian by construction, a property we term Point Gaussian Addressability.
 \item We propose Joint Support Aggregation, which turns the anisotropic supports of two neighboring points into the metric that governs local aggregation, and the Addressable Gaussian Recurrent Field, consulting the same relation once contextual features have been formed.
 \item We show on ScanNet, S3DIS, and KITTI-360 that SIP, trained end to end under point supervision alone, improves indoor and outdoor segmentation and achieves the best performance even at the sparsest input setting in each dataset.
\end{itemize}

%% file: sections/02_related_work.tex
\vspace{-6pt}
\section{Related Work}

\textbf{Point Cloud Segmentation and 3D Representation Learning.}
Point cloud segmentation has advanced through local point modeling~\citep{ref12,ref13}, point convolutions~\citep{ref14,ref15,ref16,ref17,ref18}, and
Transformer architectures~\citep{ref19,ref20,ref21,ref22,ref23}.
Pretraining~\citep{ref25,ref26,ref27}, multimodal learning~\citep{ref28,ref29},
and shared encoders~\citep{ref6} further improve point features. Image and
Gaussian cues must reach the points being labeled.

\begin{table}[!htbp]
\caption{
Comparison of representative Gaussian based methods for point cloud
understanding.
Gaussian counts are measured on the randomly selected ScanNet scene
\texttt{scene0062\_00}.
SceneSplat denotes methods that directly use pretrained Gaussian scene assets~\citep{ref40}.
The compared methods use 2D priors, a separate transfer of Gaussian
information to points, or both. SIP pairs each point with its Gaussian during reconstruction.
 }
\vspace{4pt}
\label{tab:gaussian_comparison}

\centering
\small
\setlength{\tabcolsep}{6pt}
\renewcommand{\arraystretch}{1.12}

\resizebox{\textwidth}{!}{
\begin{tabular}{@{}lcccc@{}}
\toprule
\textbf{Method}
& \textbf{Gaussian Construction}
& \textbf{2D Prior}
& \textbf{Point Transfer}
& \textbf{\# Gaussians} \\
\midrule

PanoGS~\citep{ref3}
& Free Optimization
& \textcolor{green}{\Checkmark}
& \textcolor{red}{\XSolidBrush}
& 51,610 \\

InstanceGaussian~\citep{ref10}
& Anchor Based
& \textcolor{green}{\Checkmark}
& \textcolor{red}{\XSolidBrush}
& 258,050 \\

Chorus~\citep{ref4}
& SceneSplat~\citep{ref40}
& \textcolor{green}{\Checkmark}
& \textcolor{red}{\XSolidBrush}
& 1,499,999 \\

PointGS~\citep{ref2}
& Free Optimization
& \textcolor{green}{\Checkmark}
& \textcolor{green}{\Checkmark}
& 693,096 \\

G2P~\citep{ref1}
& SceneSplat~\citep{ref40}
& \textcolor{red}{\XSolidBrush}
& \textcolor{green}{\Checkmark}
& 1,499,999 \\

\midrule

\rowcolor{mygreen}
\textbf{Ours}
& \textbf{Point Pinned}
& \textcolor{red}{\XSolidBrush}
& \textcolor{red}{\XSolidBrush}
& \textbf{51,610} \\

\bottomrule
\end{tabular}
}
\end{table}

\textbf{Gaussian Representations for Point Segmentation.}
Beyond novel view synthesis~\citep{liu2025meshaligned}, 3D Gaussian Splatting~\citep{ref11} has been used for semantic, instance, panoptic, and open vocabulary understanding, including point cloud segmentation~\citep{ref2,ref1}.
Methods that attach 2D features or masks to Gaussians predict in Gaussian space~\citep{ref7,ref8,ref9,ref10,ref3,ref4,ref37,ref39,ref40}, so disagreement across views can enter the 3D result.
CDSeg transfers 2D labels through rendering visibility~\citep{sun2026cdseg}.
PointGS transfers reconstructed attributes to points by nearest neighbor association~\citep{ref2}; G2P uses covariance based matching before distillation into a point backbone~\citep{ref1}.
Both form the point-Gaussian relation after reconstruction, when rendering has already shaped the primitives.
SIP instead keeps the source point index during reconstruction and uses Gaussian spatial support to weigh local point interactions, without any 2D prior or a separate transfer step (Table~\ref{tab:gaussian_comparison}).

%% file: sections/03_method.tex
\section{Method}
\label{sec:method}

\subsection{Overview}
\label{sec:overview}

\begin{figure*}[t]
    \centering
    \includegraphics[width=0.87\textwidth]{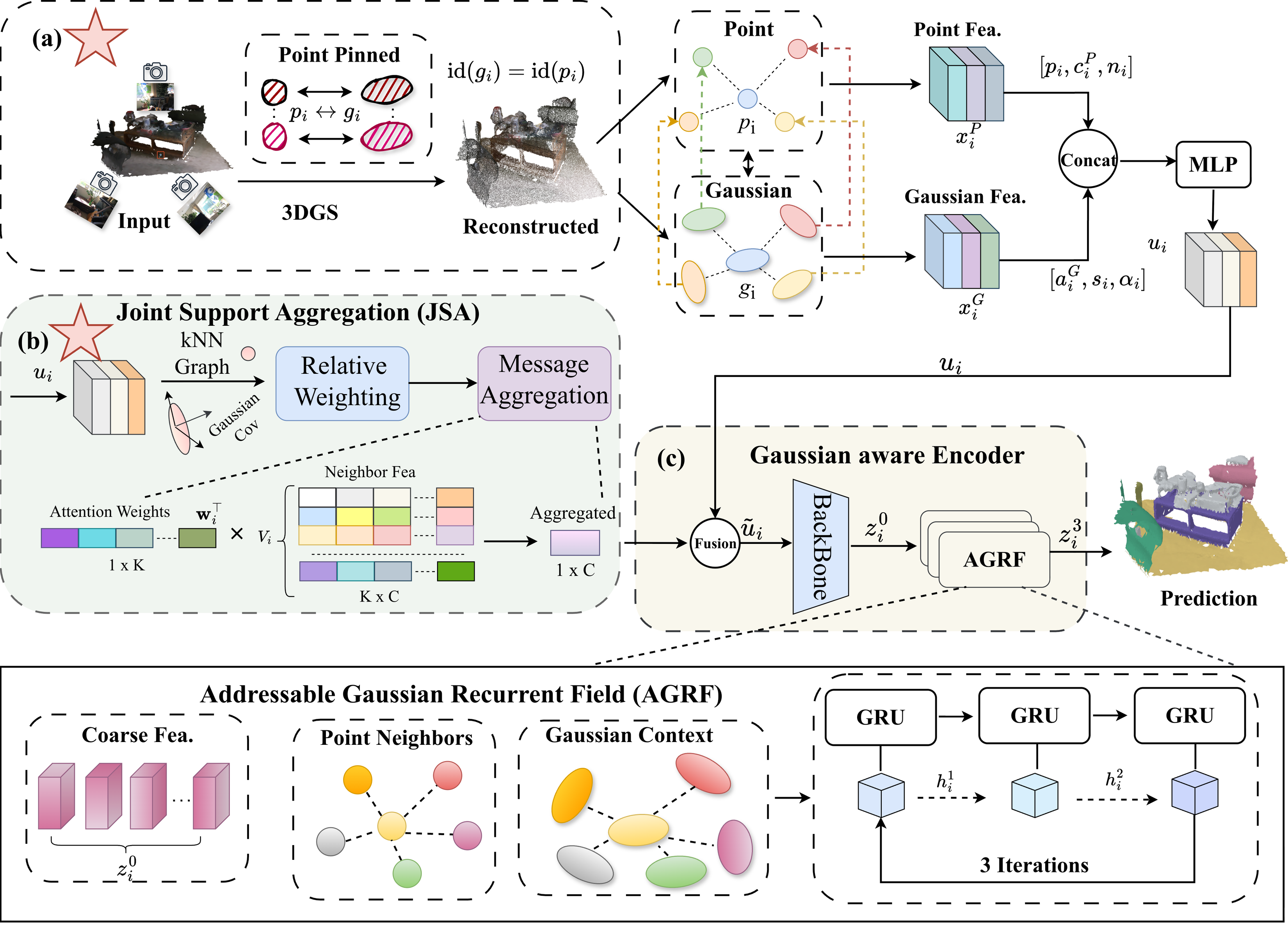}
    \caption{
    \textbf{Overview of Splat In Place (SIP).}
    \textbf{(a) Point Pinned Reconstruction} fits Gaussian $g_i$ at point
    $p_i$ and keeps their indices paired, so Gaussian attributes can be read
    directly at each point to form $u_i$.
    \textbf{(b) Joint Support Aggregation (JSA)} takes candidate neighbors
    from point kNN and uses the two Gaussians in each pair to weight their
    messages.
    \textbf{(c) Gaussian aware Encoder} combines these messages with $u_i$.
    {AGRF fuses recurrent Gaussian tokens with backbone features.}
    }
    \label{fig:feature_learning}
\end{figure*}

Given an input point cloud
$\mathcal{P}=\{(p_i,c_i^P,n_i)\}_{i=1}^{N}$
and calibrated RGB views, Splat In Place (SIP) predicts a label for every
input point. Here $p_i$, $c_i^P$, and $n_i$ are its position, color, and
normal. SIP has three stages (Figure~\ref{fig:feature_learning}).
Point Pinned Reconstruction (PPR) fits one Gaussian at $p_i$ while keeping its
source index. Joint Support Aggregation (JSA) uses the fitted Gaussians to
weight interactions between neighboring points. A point backbone processes
the aggregated features. The Addressable Gaussian Recurrent Field (AGRF) then
refines them before prediction.

\subsection{Point Pinned Reconstruction}
\label{sec:alignment}

Segmentation labels belong to the input points, so Gaussian reconstruction
keeps the same point indices. For each observation
$x_i^P=[p_i,c_i^P,n_i]$, PPR initializes one Gaussian with its center at
$p_i$ and enforces
\begin{equation}
\begin{aligned}
\mu_i &= p_i,
\qquad
\mathrm{id}(g_i)=\mathrm{id}(p_i),
\qquad
|\mathcal{G}|=N,\\[-2pt]
g_i &=
(\mu_i,\bar{s}_i,\bar{q}_i,\bar{\alpha}_i,H_i).
\end{aligned}
\label{eq:alignment}
\end{equation}
Here $\mu_i$, $\bar{s}_i$, $\bar{q}_i$, $\bar{\alpha}_i$, and $H_i$
denote the Gaussian center, scale, rotation, opacity, and spherical harmonic
coefficients. The center and index remain fixed while multiview RGB
reconstruction fits the other attributes. We denote the reconstructed
attributes by $\bar{\gamma}_i=(H_i,\bar{s}_i,\bar{q}_i,\bar{\alpha}_i)$.
The scale and rotation define the covariance
$\bar{\Sigma}_i=
R(\bar{q}_i)\operatorname{diag}(\bar{s}_i^2)R(\bar{q}_i)^\top$.
Because $p_i$ and $g_i$ retain the same index, we can retrieve
$\bar{\gamma}_i$ for $p_i$ directly:
$p_i \xrightarrow{\mathrm{index}\ i}\bar{\gamma}_i$.
We call this \emph{Point Gaussian Addressability}.

{
RGB reconstruction initializes $\bar{\gamma}_i$. AGRF predicts scale,
rotation, and opacity updates during both training and evaluation,
subject to Eq.~\ref{eq:alignment}. Point-level supervision learns the
shared predictors during training; the optimization protocol is given
in Appendix~\ref{app:optimization}.
}
We write the current scale, rotation, and opacity as $s_i$, $q_i$, and
$\alpha_i$, while the center and point index remain fixed. The base DC color
and channelwise spherical harmonic energy of $H_i$ form $a_i^G$, summarizing
fitted appearance across views. These attributes define
$\Sigma_i=R(q_i)\operatorname{diag}(s_i^2)R(q_i)^\top$,
$x_i^G=[a_i^G,s_i,\alpha_i]$, and
$u_i=\phi_{\mathrm{node}}([x_i^P;x_i^G])$. This gives each point an initial
feature. JSA then uses $\Sigma_i$ to weight the neighboring features.
Gaussian attributes thus enter both the point feature and the
relations between points.

\subsection{Joint Support Aggregation}
\label{sec:jsa}

JSA receives the point and Gaussian feature $u_i$ and spatial support
$\Sigma_i$. Nearby points can belong to different surfaces, so JSA estimates
whether a neighbor lies on the same local surface as the center point before
aggregating its feature. Point kNN provides $K$ candidate neighbors for each
point. For $j\in\mathcal{N}(i)$, let $d_{ij}=p_j-p_i$. The covariances of their
Gaussians define
\begin{equation}
\Sigma_{ij}^{J}
=
\frac{\Sigma_i+\Sigma_j}{2}
+\epsilon I,
\qquad
D_{ij}^{G}
=
d_{ij}^{\top}
\left(\Sigma_{ij}^{J}\right)^{-1}
d_{ij}.
\label{eq:joint_support}
\end{equation}
The small $\epsilon I$ term keeps the joint covariance invertible.
At the same Euclidean distance, a neighbor along the broad direction of the
paired Gaussians has a smaller $D_{ij}^{G}$ than one across their narrow
direction. Thus a neighbor across a narrow structure can receive less support
than one farther along it, even when both are selected by Euclidean kNN.
We combine this distance
with $d_{ij}$, point distance relative to local spacing
$\delta_{ij}^{\mathrm{rel}}$, relative Gaussian volume
$\Delta v_{ij}$, differences in point and Gaussian appearance
$\Delta c_{ij}^{P}$ and $\Delta c_{ij}^{G}$, and opacity difference
$\Delta\alpha_{ij}$:
\begin{equation}
e_{ij}
=
\left[
d_{ij},
\delta_{ij}^{\mathrm{rel}},
D_{ij}^{G},
\Delta v_{ij},
\Delta c_{ij}^{P},
\Delta c_{ij}^{G},
\Delta\alpha_{ij}
\right].
\label{eq:joint_relation}
\end{equation}
The volume term compares the extent of the two Gaussians; the color terms
keep observed point color separate from appearance fitted across views. We
use $e_{ij}$ to score and aggregate the candidate neighbors:
\begin{equation}
\begin{aligned}
r_{ij}
&=
\frac{Q(u_i)^\top K(u_j)}{\sqrt{d_f}}
+
\phi_{\mathrm{rel}}(e_{ij})
-
\frac{1}{2}\log\left(1+D_{ij}^{G}\right),\\
w_{ij}
&=
\operatorname{softmax}_{j\in\mathcal{N}(i)}(r_{ij}),
\qquad
m_i
=
\sum_{j\in\mathcal{N}(i)}
w_{ij}V(u_j).
\end{aligned}
\label{eq:relative_weighting}
\end{equation}
$d_f$ is the feature dimension.
$Q(\cdot)$, $K(\cdot)$, and $V(\cdot)$ are learned maps of the point features, while
$\phi_{\mathrm{rel}}$ maps $e_{ij}$ to a score. Feature similarity and the
relative terms compare the two points; the Gaussian distance reduces the
score for displacement across their spatial support. Together, these cues
estimate whether $j$ belongs to the same local surface as $i$.
The softmax compares all candidate neighbors of point $i$, and
their weighted features form $m_i$.

\subsection{Gaussian Aware Encoder}
\label{sec:gaussian_encoder}

JSA gives each point a weighted message from its neighbors. We add this
message to the point feature through a learned residual:
$\tilde{u}_i=u_i+\phi_{\mathrm{fuse}}([u_i;m_i])$.
A point backbone processes the fused features. By default, we use the first
three encoder stages of Utonia~\citep{ref6} and write the feature associated
with $p_i$ as
$z_i^0=\operatorname{Backbone}(\{\tilde{u}_i\}_{i=1}^{N})_i$.
Other backbones are compared in Appendix~\ref{app:network}.

{
AGRF jointly refines Gaussian support and task tokens. It initializes
$h_i^0$ from $c_i^P$ and $\bar{\gamma}_i$, with locally normalized
spatial support. Let
$\gamma_i^t=(H_i,s_i^t,q_i^t,\alpha_i^t)$,
with $\gamma_i^0=\bar{\gamma}_i$.
At iteration $t$, the recurrent descriptor $\tilde e_{ij}^{t-1}$
encodes displacement, current joint support, opacity, and appearance
differences (Appendix~\ref{app:network}). The neighbor weights are
\begin{equation}
a_{ij}^{t}
=
\operatorname{softmax}_{j\in\mathcal N(i)}
\phi_{\mathrm{task}}
\left(h_i^{t-1},h_j^{t-1},\tilde e_{ij}^{t-1}\right).
\label{eq:task_affinity}
\end{equation}
The aggregated message
$m_i^t=\sum_{j\in\mathcal N(i)}a_{ij}^tV_h(h_j^{t-1})$
updates the token through
$h_i^t=\mathcal R(h_i^{t-1},m_i^t)$,
where $\mathcal R$ comprises a GRU, residual mixing, and normalization.
Parameter heads map $h_i^t$ to bounded increments in
$(s_i,q_i,\alpha_i)$ relative to $\bar{\gamma}_i$.
The resulting $\Sigma_i^t$ and $\alpha_i^t$ determine the spatial
support and opacity terms in the next iteration.

After $T=3$ iterations with shared parameters,
$z_i^T=\operatorname{Fusion}(z_i^0,h_i^T)$
provides the point representation for classification.
Fusion projects $h_i^T$ into the backbone feature space and adds
a bounded residual to $z_i^0$.
}
The predictions from $z_i^1$ and $z_i^2$ are also supervised during
training. Cross-entropy and Dice losses supervise all three iterations and
update the Gaussian attributes, node encoder, JSA, backbone, and AGRF. Further implementation
details are in Appendix~\ref{app:implementation}.

%% file: sections/04_experiments.tex
\section{Experiments}
\label{sec:experiments}
\setlength{\belowcaptionskip}{3pt}

\textbf{Datasets and evaluation.}
We evaluate point segmentation on ScanNet v2~\citep{ref35}, S3DIS~\citep{ref34},
and KITTI-360~\citep{ref36}. On ScanNet, we train with all 1,201 training
scenes and report validation mIoU on the 312 validation scenes and 20 semantic
classes. Inspired by PointGS~\citep{ref2}, we generate RGB views for S3DIS
by projecting the colored point clouds. We train with ten randomly selected
rooms outside Area 5 and evaluate on Area 5. For KITTI-360, we randomly select
ten accumulated point-cloud windows from the official 3D training split and
evaluate on the official validation split, using calibrated camera views.
For S3DIS and KITTI-360, all compared methods are retrained on the same
selected rooms or windows. To examine input density, we subsample the original
points before reconstruction and fit Gaussians for each retained set. We
rebuild the neighborhoods and evaluate on the retained points. For ScanNet and
S3DIS, High, Medium, and Low denote 75\%, 50\%, and 25\% point retention.
These columns average IoU only over the selected challenging classes.

\textbf{Implementation details.}
We reconstruct one Gaussian per input point, keeping its center and source
index fixed while fitting its appearance and spatial support to RGB views.
RGB fitting is based on the reconstruction setup used in SAGA~\citep{ref37}.
The segmentation model uses the first three Utonia encoder stages, initialized
at random, and three AGRF updates. We train the segmentation network with
AdamW at a learning rate of $10^{-5}$. Gaussian scale, rotation, opacity,
and spherical harmonic coefficients receive the point-level loss at a
learning rate of $3\times10^{-5}$.
{
At evaluation, network weights remain fixed, while Gaussian adaptation
and point-feature fusion follow the training forward computation
without segmentation-label gradients.
}

\subsection{Segmentation Results}
\label{sec:main_results}

\textbf{Semantic segmentation.}
ScanNet tests point segmentation when captured RGB views are available for
Gaussian reconstruction. We compare SIP with 2D-to-point methods, point
encoders, Gaussian segmentation methods, and G2P's transfer of Gaussian
information to points. Alongside whole-scene mIoU, we measure classification
near class boundaries and the alignment of predicted boundaries with ground
truth. SIP reaches 78.7 mIoU on the full validation input, 0.8 above G2P
(Table~\ref{tab:scannet_semantic}).

\begin{table}[H]
\centering
\caption{
\textbf{Semantic segmentation on ScanNet.}
Full-input mIoU covers 20 classes; \mbox{B-mIoU} and \mbox{B-F} denote Boundary mIoU and
Boundary F-score. High, Medium, and Low average six challenging classes at
75\%, 50\%, and 25\% point retention, respectively.
}
\label{tab:scannet_semantic}

\footnotesize
\setlength{\aboverulesep}{1pt}
\setlength{\belowrulesep}{1pt}
\setlength{\tabcolsep}{1.6pt}
\renewcommand{\arraystretch}{1.0}

\begin{tabularx}{\linewidth}
{p{0.36\linewidth}*{6}{>{\raggedleft\arraybackslash}X}}
\toprule
\textbf{Method}
& \multicolumn{3}{c}{\textbf{Full input}}
& \multicolumn{3}{c}{\textbf{Challenging classes}} \\
\cmidrule(lr){2-4}\cmidrule(lr){5-7}
& \textbf{mIoU}
& \textbf{B-mIoU}
& \textbf{B-F}
& \textbf{High}
& \textbf{Medium}
& \textbf{Low} \\
\midrule

\multicolumn{7}{l}{\textit{2D / Cross modal}} \\
VMVF~\citep{ref41} & 72.2 & 32.2 & 31.1 & 43.4 & 42.8 & 40.1 \\
BPNet~\citep{ref42} & 70.7 & 34.2 & 32.1 & 46.2 & 41.4 & 45.2 \\

\rowcolor{secondpink}
UniPre3D~\citep{ref29}
& 75.6 & \underline{36.8} & 39.2 & 52.9 & \underline{54.8} & 51.3 \\

\midrule
\multicolumn{7}{l}{\textit{Geometric}} \\
MinkUNet~\citep{ref14} & 68.9 & 32.5 & 29.5 & 40.2 & 45.9 & 47.8 \\

\rowcolor{secondpink}
Stratified Transformer~\citep{ref43}
& 72.2 & 31.8 & 29.9 & 50.9 & 52.5 & \underline{54.2} \\

PTv3~\citep{ref23} & 75.1 & 36.2 & 38.1 & 47.7 & 52.0 & 49.1 \\
Swin3D~\citep{ref22} & 74.5 & 29.8 & 37.7 & 51.8 & 46.5 & 44.3 \\
OctFormer~\citep{ref21} & 70.6 & 34.7 & 36.9 & 45.1 & 49.3 & 42.1 \\

\midrule
\multicolumn{7}{l}{\textit{Gaussian based}} \\

\rowcolor{secondpink}
PanoGS~\citep{ref3}
& 72.4 & 35.3 & 37.8 & \underline{53.2} & 53.6 & 44.5 \\

PointGS~\citep{ref2} & 69.8 & 30.2 & 36.4 & 45.5 & 50.6 & 50.7 \\
Chorus (Decoder)~\citep{ref4} & 69.4 & 32.3 & 38.2 & 48.4 & 47.1 & 43.6 \\
Chorus (FT)~\citep{ref4} & 74.1 & 35.9 & \underline{40.2} & \textbf{57.2} & 51.3 & 53.7 \\

\midrule
\multicolumn{7}{l}{\textit{Point Gaussian}} \\

\rowcolor{secondpink}
G2P~\citep{ref1}
& \underline{77.9} & \underline{36.8} & 39.9 & 52.8 & 53.5 & 48.8 \\

\rowcolor{mygreen}
\textbf{Ours}
& \textbf{78.7}
& \textbf{37.2}
& \textbf{40.8}
& 51.7
& \textbf{55.8}
& \textbf{58.1} \\

\bottomrule
\end{tabularx}
\end{table}

The boundary columns of Table~\ref{tab:scannet_semantic} test whether the
overall gain extends to class interfaces. SIP's 37.2 Boundary mIoU, against
36.8 for the nearest baselines, indicates fewer classification errors around
ground-truth class interfaces. Its Boundary F-score of 40.8, versus 40.2 for
Chorus (FT), indicates that the predicted interfaces lie closer to ground
truth. The challenging-class results expose a second difference: Chorus (FT)
leads at 75\% point retention, whereas SIP leads at 50\% and 25\%. At the
sparsest level it scores 58.1 against the next best 54.2, consistent with
joint Gaussian support helping when fewer points define a neighborhood.

S3DIS tests the representation when RGB views are projected from the colored
points. We retrain the point and Gaussian baselines on the same ten rooms. On
Area 5 (Table~\ref{tab:s3dis_semantic}), SIP reaches 60.8 mIoU, 3.2 above
Chorus (FT). Its 38.9
Boundary mIoU exceeds the nearest baseline by 1.0 point, showing more correct
labels near class interfaces; its 41.8 Boundary F-score exceeds Chorus (FT)
by 1.3 points, showing closer alignment of those interfaces. SIP also leads
on the challenging classes at every retention level. At 25\% retention, it
scores 65.4 against 60.2 for Chorus (FT), and the three-level mean is 65.5
against 59.1. Gaussian appearance and spatial support remain useful even
when the reconstruction views are generated from the points themselves.

\begin{table}[H]
\centering
\caption{
\textbf{Semantic segmentation on S3DIS Area 5.}
Full-input mIoU covers 13 classes; B-mIoU and B-F denote Boundary mIoU and
Boundary F-score. High, Medium, and Low average seven challenging classes at
75\%, 50\%, and 25\% point retention; Mean averages these three scores.
}
\label{tab:s3dis_semantic}

\footnotesize
\setlength{\tabcolsep}{1.7pt}
\renewcommand{\arraystretch}{1.03}

\begin{tabularx}{\linewidth}
{p{0.32\linewidth}*{7}{>{\raggedleft\arraybackslash}X}}
\toprule
\textbf{Method}
& \multicolumn{3}{c}{\textbf{Full input}}
& \multicolumn{4}{c}{\textbf{Challenging classes}} \\
\cmidrule(lr){2-4}\cmidrule(lr){5-8}
& \textbf{mIoU}
& \textbf{B-mIoU}
& \textbf{B-F}
& \textbf{High}
& \textbf{Medium}
& \textbf{Low}
& \textbf{Mean} \\
\midrule

PanoGS~\citep{ref3}
& 47.7 & 36.2 & 35.4 & 42.0 & 42.0 & 40.8 & 41.6 \\

PointGS~\citep{ref2}
& 49.6 & 35.9 & 36.7 & 47.6 & 49.7 & 46.2 & 47.9 \\

UniPre3D~\citep{ref29}
& 52.7 & \underline{37.9} & 39.5 & 57.3 & 55.0 & 51.3 & 54.5 \\

G2P~\citep{ref1}
& 49.2 & 37.2 & 40.2 & 55.5 & 55.3 & 55.6 & 55.4 \\

Chorus (Decoder)~\citep{ref4}
& 42.4 & 32.1 & 37.2 & 51.1 & 51.4 & 50.9 & 51.1 \\

\rowcolor{secondpink}
Chorus (FT)~\citep{ref4}
& \underline{57.6}
& 37.4
& \underline{40.5}
& \underline{61.2}
& \underline{56.1}
& \underline{60.2}
& \underline{59.1} \\

\midrule

\rowcolor{mygreen}
\textbf{Ours}
& \textbf{60.8}
& \textbf{38.9}
& \textbf{41.8}
& \textbf{65.5}
& \textbf{65.6}
& \textbf{65.4}
& \textbf{65.5} \\

\bottomrule
\end{tabularx}
\end{table}

KITTI-360 tests whether sparse outdoor input changes this ranking. We retrain
G2P and both Chorus variants on the same ten windows. On the official
validation split in Table~\ref{tab:kitti360_semantic}, SIP obtains 57.2 mIoU
against 50.4 for Chorus (FT).
After 75\%
of points are removed before reconstruction, SIP retains 53.1, exceeding
Chorus (FT) by 5.3 points and G2P by 12.7. The gain extends the sparse-input
result to roads, vegetation, and distant structures with uneven point sampling.

\textbf{Instance segmentation.}
To test whether the learned point features also support grouping, we feed
them to a parallel instance mask branch. We compare with PanoGS, G2P,
Chorus, and InstanceGaussian~\citep{ref10} under one matched-mask mIoU rule
in Table~\ref{tab:instance_segmentation}.
SIP ranks first on ScanNet at 56.1, a 1.7-point gain
over InstanceGaussian. On S3DIS Area 5 it reaches 54.7, below
InstanceGaussian's 56.6 but above the other baselines. This downstream
comparison shows
that the representation can support instance masks as well as semantic
labels. Branch and metric details are given in Appendix~\ref{app:instance}.

\begin{table}[H]
\centering
\begin{minipage}[t]{0.485\linewidth}
\vspace{0pt}
\caption{\raggedright\textbf{KITTI-360 semantic segmentation.} All-class mIoU; 50\% and 75\% denote points removed before reconstruction.}
\label{tab:kitti360_semantic}
\footnotesize
\setlength{\tabcolsep}{3pt}
\renewcommand{\arraystretch}{1.06}
\begin{tabularx}{\linewidth}{Xrrr}
\toprule
\textbf{Method} & \textbf{Full} & \textbf{50\%} & \textbf{75\%} \\
\midrule
Chorus (Decoder) & 41.7 & 40.1 & 38.4 \\
G2P & 43.2 & 41.8 & 40.4 \\
\rowcolor{secondpink}
Chorus (FT) & \underline{50.4} & \underline{49.6} & \underline{47.8} \\
\midrule
\rowcolor{mygreen}
\textbf{Ours} & \textbf{57.2} & \textbf{55.2} & \textbf{53.1} \\
\bottomrule
\end{tabularx}
\end{minipage}
\hfill
\begin{minipage}[t]{0.485\linewidth}
\vspace{0pt}
\caption{\raggedright\textbf{Indoor instance segmentation.} Matched-mask mIoU.}
\label{tab:instance_segmentation}
\footnotesize
\setlength{\tabcolsep}{3pt}
\renewcommand{\arraystretch}{1.06}
\begin{tabularx}{\linewidth}{Xrr}
\toprule
\textbf{Method} & \textbf{ScanNet} & \textbf{S3DIS} \\
\midrule
PanoGS & 45.8 & 47.7 \\
G2P & 47.8 & 49.4 \\
Chorus (Decoder) & 42.0 & 44.3 \\
Chorus (FT) & 53.1 & 51.8 \\
\rowcolor{secondpink}
InstanceGaussian & \underline{54.4} & \textbf{56.6} \\
\midrule
\rowcolor{mygreen}
\textbf{Ours} & \textbf{56.1} & \underline{54.7} \\
\bottomrule
\end{tabularx}
\end{minipage}
\end{table}

\subsection{Feature and Scene Analysis}
\label{sec:analysis}

\begin{figure}[H]
\centering
\begingroup
\setlength{\unitlength}{\linewidth}
\begin{picture}(0.91,0.635)
\put(0,0){\includegraphics[width=0.91\linewidth]{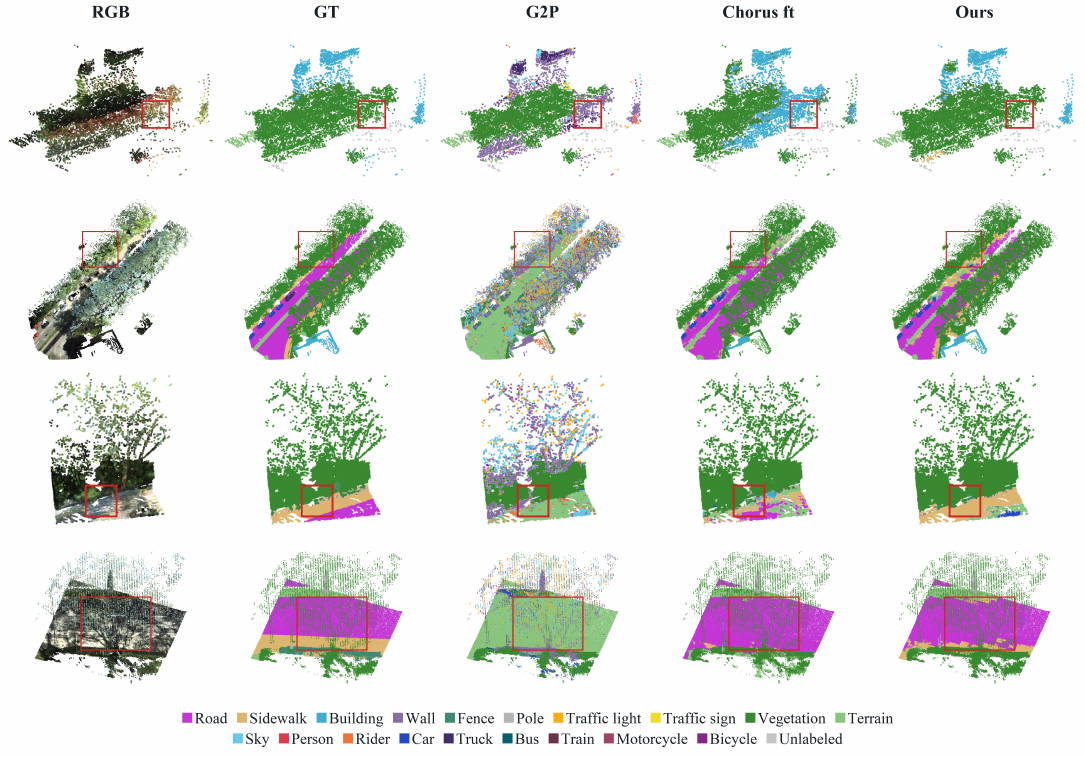}}
\put(0.631,0.00853){\color{white}\rule{0.130\linewidth}{0.0133\linewidth}}
\end{picture}
\endgroup
\vspace{0pt}
\caption{
\textbf{KITTI-360 qualitative results.}
Rows show four scenes; columns show RGB, ground truth, G2P~\citep{ref1},
Chorus (FT)~\citep{ref4}, and SIP. Red boxes mark areas.
}
\label{fig:kitti360_qualitative}
\end{figure}

The KITTI-360 examples make the aggregate result visible at class interfaces.
In the first row of Figure~\ref{fig:kitti360_qualitative}, both baselines
assign other classes to the red-boxed vegetation patch, while SIP recovers
the ground-truth class. The lower rows focus on road, sidewalk, and terrain
regions: G2P scatters labels through them, whereas SIP follows the larger
GT regions and their boundaries more closely.

\begin{figure}[H]
\centering
\includegraphics[width=\linewidth]{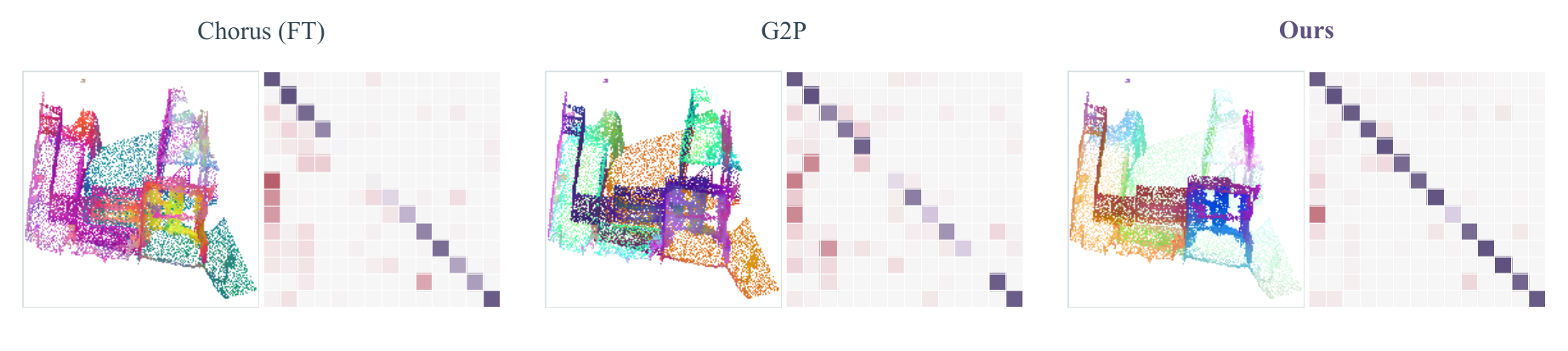}
\caption{
\textbf{Feature organization and class confusion on ScanNet.}
Top: independently fitted PCA feature maps for each method. Bottom:
row-normalized class-confusion matrices. Matrix rows denote ground truth
and columns denote predictions in the class order in
Appendix~\ref{app:feature_visualization}; purple marks correct predictions
and pink marks cross-class errors.
}
\label{fig:pca_scannet}
\end{figure}

The ScanNet feature maps and confusion matrices trace this distinction from
representation to prediction. Within each independently fitted PCA map in
Figure~\ref{fig:pca_scannet}, SIP's pre-classification features vary more
coherently over the scene's structures than those of G2P and Chorus (FT).
For the same points, its confusion matrix shows fewer door and window points
assigned to wall. The spatial organization of the features is thus reflected
in more accurate decisions between adjacent classes.

\begin{figure}[H]
\centering
\includegraphics[width=\linewidth,trim=17bp 7.4bp 11.6bp 24.4bp,clip]{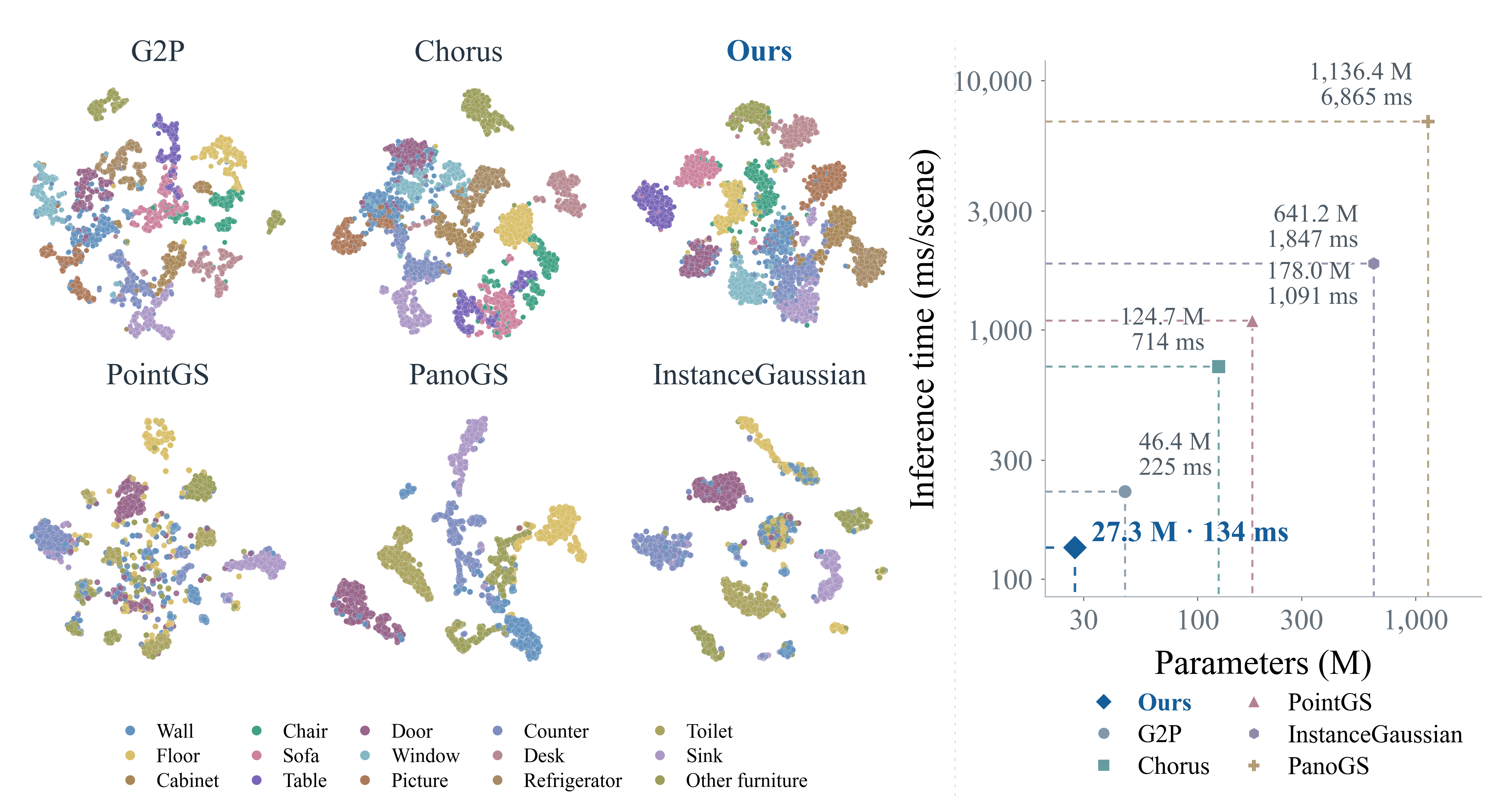}
\vspace{-5pt}
\caption{
\textbf{Feature separability and efficiency.}
Left: t-SNE features colored by ground-truth semantic class.
Right: model size versus inference latency; lower is better.
}
\label{fig:efficiency}
\end{figure}

Figure~\ref{fig:efficiency} shows t-SNE embeddings of features at the same
ScanNet points. In these embeddings, semantic classes overlap less for SIP
than for G2P, Chorus, and PointGS. SIP also has the smallest model and lowest
latency among the six methods shown: 27.3M parameters and 134 ms per scene. Relative
to G2P, it uses 41\% fewer parameters and takes 40\% less inference time under
the same protocol. Embedding settings appear in
Appendix~\ref{app:feature_visualization}.

\subsection{Ablation Studies}
\label{sec:ablation}

To locate where Gaussians help, we compare three ways to use them on S3DIS
Area 5. Direct concatenation adds their attributes to point features.
Shuffled pairing retains JSA and the same attributes but breaks their
source-point assignment. The support comparison keeps that assignment
fixed and changes the covariance used to weight neighbors. Together these
variants separate attribute presence, point ownership, and pairwise geometry.

\begin{table}[H]
\centering

\begin{minipage}[t]{0.485\linewidth}
\vspace{0pt}
\caption{
\textbf{Addressability ablation.}
G: Gaussian attributes; P: correct source-point pairing.
}
\label{tab:ablation_representation}

\small
\setlength{\tabcolsep}{3pt}
\renewcommand{\arraystretch}{1.07}

\begin{tabularx}{\linewidth}{Xcccr}
\toprule
\textbf{Variant}
& \textbf{G}
& \textbf{P}
& \textbf{JSA}
& \textbf{mIoU} \\
\midrule

Point only
& -- & -- & -- & 47.9 \\

Direct concat
& \textcolor{green}{\Checkmark}
& \textcolor{green}{\Checkmark}
& --
& 42.9 \\

\rowcolor{secondpink}
Shuffled pairing
& \textcolor{green}{\Checkmark}
& \textcolor{red}{\XSolidBrush}
& \textcolor{green}{\Checkmark}
& \underline{56.6} \\

\midrule

\rowcolor{mygreen}
\textbf{Full}
& \textcolor{green}{\Checkmark}
& \textcolor{green}{\Checkmark}
& \textcolor{green}{\Checkmark}
& \textbf{60.8} \\

\bottomrule
\end{tabularx}
\end{minipage}
\hfill
\begin{minipage}[t]{0.485\linewidth}
\vspace{0pt}

\caption{
\textbf{JSA ablation.}
Rows progressively introduce relative reasoning and Gaussian support.
}
\label{tab:ablation_jsa}

\small
\setlength{\tabcolsep}{3pt}
\renewcommand{\arraystretch}{1.07}

\begin{tabularx}{\linewidth}{Xcr}
\toprule
\textbf{Aggregation}
& \textbf{Support}
& \textbf{mIoU} \\
\midrule

Direct concat & -- & 42.9 \\
Feature affinity & -- & 52.1 \\
+ Relative relation & -- & 52.8 \\

\rowcolor{secondpink}
+ Single support
& $\Sigma_i$
& \underline{53.5} \\

\midrule

\rowcolor{mygreen}
\textbf{Joint support (JSA)}
& $\Sigma_{ij}^{J}$
& \textbf{60.8} \\

\bottomrule
\end{tabularx}
\end{minipage}
\end{table}

Direct concatenation scores 42.9 mIoU, below the point-only model's 47.9 in
the addressability comparison of Table~\ref{tab:ablation_representation}.
Extra Gaussian channels alone do not improve segmentation. Shuffling the
point-Gaussian assignments reduces the JSA result from 60.8 to 56.6, showing
why the correct owner matters. The support comparison in
Table~\ref{tab:ablation_jsa} keeps ownership fixed: the center covariance
gives 53.5 mIoU, while joint support reaches 60.8. JSA benefits from the
neighbor's spatial extent as well as the center's. Backbone variants appear
in Appendix~\ref{app:network}.

{AGRF updates Gaussian support and task tokens over the same
point neighborhoods, then fuses the tokens with the backbone features.} The
iteration comparison in Table~\ref{tab:agrf_updates} of
Appendix~\ref{app:diagnostics} measures its effect on S3DIS Area 5: three
updates raise mIoU from 57.7 to 60.8,
Boundary mIoU from 34.5 to 38.9, and Boundary F-score from 38.8 to
41.8 relative to removing AGRF. The first boundary gain means fewer wrong
labels near class interfaces; the second means those interfaces are placed
closer to ground truth. The refinement therefore improves both local class
decisions and boundary placement. Three updates perform best; two score
below the version without AGRF.

\textbf{Gaussian updates during segmentation training.}
We test whether updating Gaussian attributes with the segmentation loss
improves mIoU (Table~\ref{tab:gaussian_update_ablation}). All four settings
use the same data splits and initialization and train the segmentation
network with Gaussian inputs. Gaussian centers, source-point indices, and
primitive counts remain fixed.

\begin{table}[H]
\centering
\caption{\textbf{Gaussian update ablation.} A \textcolor{green}{\Checkmark}
marks an attribute updated throughout segmentation training. We report
mIoU (\%), with green for full updates and pink for the best alternative.}
\label{tab:gaussian_update_ablation}
\small
\setlength{\tabcolsep}{3.5pt}
\renewcommand{\arraystretch}{1.09}
\begin{tabularx}{\linewidth}{p{.235\linewidth}*{4}{>{\centering\arraybackslash}X}*{3}{>{\raggedleft\arraybackslash}p{.12\linewidth}}}
\toprule
\textbf{Setting} & $s_i$ & $q_i$ & $\alpha_i$ & $H_i$
& \textbf{ScanNet} & \textbf{S3DIS} & \textbf{KITTI-360} \\
\midrule
Fixed
& \textcolor{red}{\XSolidBrush} & \textcolor{red}{\XSolidBrush}
& \textcolor{red}{\XSolidBrush} & \textcolor{red}{\XSolidBrush}
& 76.1 & 57.3 & 55.8 \\
Shape
& \textcolor{green}{\Checkmark} & \textcolor{green}{\Checkmark}
& \textcolor{red}{\XSolidBrush} & \textcolor{red}{\XSolidBrush}
& 77.4 & \cellcolor{secondpink}\underline{59.4} & 56.6 \\
Shape + opacity
& \textcolor{green}{\Checkmark} & \textcolor{green}{\Checkmark}
& \textcolor{green}{\Checkmark} & \textcolor{red}{\XSolidBrush}
& \cellcolor{secondpink}\underline{77.9} & 58.2
& \cellcolor{secondpink}\underline{57.1} \\
\rowcolor{mygreen}
\textbf{Shape + opacity + SH}
& \textcolor{green}{\Checkmark} & \textcolor{green}{\Checkmark}
& \textcolor{green}{\Checkmark} & \textcolor{green}{\Checkmark}
& \textbf{78.7} & \textbf{60.8} & \textbf{57.2} \\
\bottomrule
\end{tabularx}
\end{table}

Updating all attributes yields the highest mIoU, with gains of 2.6, 3.5,
and 1.4 points over fixed Gaussians on ScanNet, S3DIS, and KITTI-360,
respectively. With captured multiview RGB on ScanNet, mIoU improves at every
step. With RGB views projected from S3DIS point clouds, adding opacity
updates lowers mIoU from 59.4 to 58.2, and adding SH updates raises it to
60.8. For sparse KITTI-360 LiDAR with calibrated RGB, shape and opacity
contribute 1.3 of the 1.4 points.

\begin{samepage}
\textbf{Sensitivity to input corruption.}
On S3DIS Area~5, we refit Gaussians and recompute neighborhoods for each
condition, then evaluate the same checkpoint on the original labeled points.
We displace copies of $5\%$ of the input points ($\rho_{\mathrm{out}}$)
by 10--30\,cm, either independently ($\chi_{\mathrm{sc}}$) or with a shared
displacement in each of five groups. For misalignment, we shift the camera
centers by $\delta_x=8$\,cm along the positive world $x$ axis with the images
and points fixed. The indicator $\chi_{\mathrm{cal}}$ marks the original calibration.
\par
\end{samepage}

\begin{table}[H]
\centering
\caption{\textbf{Input corruption on S3DIS Area~5.} Metrics (\%) follow Appendix~\ref{app:evaluation}.}
\label{tab:input_corruption}
\small
\setlength{\tabcolsep}{3.5pt}
\renewcommand{\arraystretch}{1.09}
\begin{tabularx}{\linewidth}{p{.235\linewidth}*{4}{>{\centering\arraybackslash}X}*{3}{>{\raggedleft\arraybackslash}p{.12\linewidth}}}
\toprule
\textbf{Setting}
& $\chi_{\mathrm{sc}}$
& $\rho_{\mathrm{out}}$
& $\chi_{\mathrm{cal}}$
& $\delta_x$
& \textbf{mIoU} & \textbf{B-mIoU} & \textbf{B-F} \\
\midrule
\rowcolor{mygreen}
\textbf{Default}
& \textcolor{red}{\XSolidBrush} & \textcolor{red}{\XSolidBrush} & \textcolor{green}{\Checkmark} & \textcolor{red}{\XSolidBrush}
& \textbf{60.8} & \textbf{38.9} & \textbf{41.8} \\
Scattered
& \textcolor{green}{\Checkmark} & 5\% & \textcolor{green}{\Checkmark} & \textcolor{red}{\XSolidBrush}
& 52.6 & 31.7 & 32.5 \\
Clustered
& \textcolor{red}{\XSolidBrush} & 5\% & \textcolor{green}{\Checkmark} & \textcolor{red}{\XSolidBrush}
& \cellcolor{secondpink}\underline{58.1} & 34.6 & 35.2 \\
Misaligned
& \textcolor{red}{\XSolidBrush} & \textcolor{red}{\XSolidBrush} & \textcolor{red}{\XSolidBrush} & 8\,cm
& 57.7 & \cellcolor{secondpink}\underline{37.7} & \cellcolor{secondpink}\underline{40.8} \\
\bottomrule
\end{tabularx}
\end{table}

Scattered outliers cause the largest drops, reducing mIoU by 8.2 points and
B-F by 9.3 points relative to Default (Table~\ref{tab:input_corruption}). Each
added point anchors a Gaussian, so scattered outliers may affect more
neighborhoods than the same number of clustered outliers. Clustered outliers
and RGB--point misalignment yield similar mIoU (58.1 vs.\ 57.7). The clustered
condition scores 3.1 points lower in B-mIoU and 5.6 points lower in B-F.
Similar mIoU can therefore mask boundary degradation.

\setlength{\belowcaptionskip}{0pt}

%% file: sections/05_conclusion.tex
\section{Conclusion}
\label{sec:conclusion}

This paper introduces Splat In Place (SIP), a segmentation-oriented reconstruction scheme that establishes the point-Gaussian relation during reconstruction rather than recovering it afterwards.
By pinning every Gaussian to the point that spawned it, SIP grants each point direct access to its own optimized Gaussian state, a property we term Point Gaussian Addressability.
Building on this access, Joint Support Aggregation turns the anisotropic supports of two neighboring points into the metric that governs local aggregation, while the Addressable Gaussian Recurrent Field consults the same relation once contextual features have been formed, refining both local class decisions and boundary placement.
Across ScanNet, S3DIS, and KITTI-360, SIP outperforms 2D-guided, geometric, and Gaussian-based baselines, and leads at the sparsest input density.

\textbf{Limitations and Future Work.}

While SIP performs well here, its evaluation follows established benchmarks, whose scene scale and class vocabulary are fixed in advance and may not reveal the full behavior of a point-indexed Gaussian representation.
Assessing SIP on larger and more diverse scene collections is therefore an important direction for future work, together with extending the addressable representation to panoptic and open-vocabulary settings. These directions can make point-pinned Gaussians a general interface between reconstruction and 3D understanding.

%% file: sections/06_statements.tex
\subsection*{AI Use Statement}
We used generative AI tools to organize the paper's argument and revise its
wording, including how the method and experiments are explained. We also used
them to search and summarize related literature, discuss the interpretation
of reported comparisons, and refine figure and table layouts and visual
comparisons. The authors designed and ran the experiments; AI tools did not
generate the reported measurements. The authors reviewed and revised the
AI-assisted text, citations, numerical results, and figures against the
underlying work and take responsibility for the final manuscript.

\subsection*{Ethics Statement}
All experiments use previously released ScanNet, S3DIS, and KITTI-360 data;
we collect no new real-world observations. These datasets contain
captured indoor and street scenes, so reuse of their RGB images should follow
the dataset terms and applicable privacy safeguards. Errors on rare classes
and sparsely observed areas may matter in downstream driving systems.
Benchmark accuracy alone does not establish safety for deployment.

\subsection*{Reproducibility Statement}
Section~\ref{sec:method} describes reconstruction, neighborhood weights,
and recurrent updates. Section~\ref{sec:experiments}
reports the datasets, evaluation protocols, training settings, comparisons,
and ablations. Appendices~\ref{app:implementation} and~\ref{app:evaluation}
detail architecture, optimization, and data;
Appendix~\ref{app:analyses} contains additional visualizations.

%% file: sections/07_appendix.tex
\section{Implementation Details}
\label{app:implementation}

\subsection{Point-Pinned Reconstruction}
\label{app:reconstruction}

Each input point initializes one Gaussian. We fit scale, rotation, opacity,
and spherical harmonic (SH) coefficients to calibrated RGB views, using
the RGB fitting settings of SAGA~\citep{ref37}. The Gaussian center and
source-point index remain fixed.

We retrieve each Gaussian by its source-point index. DC color, channelwise
SH energy, scale, and opacity form the Gaussian node descriptor. Scale and
rotation define the covariance used by JSA.

\subsection{Network Architecture}
\label{app:network}

\textbf{Joint attribute learning.}
The node encoder combines point coordinates, color, and normals with the
Gaussian node descriptor. For each point kNN pair, JSA weights the message
using feature similarity, the Mahalanobis term from the joint covariance,
and relative point and Gaussian attributes. The aggregated message
updates the node feature before the point backbone.

\textbf{Point backbone.}
We evaluate Utonia~\citep{ref6}, Point Transformer V3
(PTv3)~\citep{ref23}, and Stratified Transformer~\citep{ref43}, using
the first three encoder stages of each backbone.
Utonia is the default configuration. The backbone comparison on S3DIS
Area 5 is reported in Table~\ref{tab:app_backbones}.

\textbf{Recurrent refinement.}
{
The recurrent descriptor $\tilde e_{ij}^t$ contains normalized
displacement, log-transformed joint Mahalanobis distance,
normalized joint log-volume, $\alpha_i^t$, $\alpha_j^t$,
and point-color and fitted-appearance differences.
It is recomputed at each iteration.
The seven-dimensional predictor $\phi_\Delta$ outputs three log-scale
increments, a three-dimensional rotation increment, and one
opacity-logit increment. Starting from $b_i^0=0$, we accumulate
$b_i^t=b_i^{t-1}+\phi_\Delta(h_i^t)/T$ and obtain
$\gamma_i^t=\mathcal U(\bar{\gamma}_i,\tanh b_i^t)$.
The transformation $\mathcal U$ applies bounded scale, rotation,
and opacity changes to the reconstructed attributes while preserving
Eq.~\ref{eq:alignment}. The final prediction uses $z_i^3$.
} We also supervise the predictions after
the first two updates during training.

\begin{table}[!htbp]
\centering
\caption{\textbf{SIP architecture.}}
\label{tab:app_settings}
\small
\setlength{\tabcolsep}{4pt}
\renewcommand{\arraystretch}{1.12}
\begin{tabularx}{\linewidth}{p{0.36\linewidth}X}
\toprule
\textbf{Component} & \textbf{Configuration} \\
\midrule
Gaussian representation & One primitive per input point with a fixed center and index \\
Point descriptor & Coordinates, color, and normals \\
Gaussian node descriptor & DC color, channelwise SH energy, scale, and opacity \\
JSA & Point kNN with weights from feature affinity and joint support \\
Point backbone & First three encoder stages of Utonia, PTv3, or Stratified Transformer; Utonia by default \\
AGRF & {Three shared Gaussian/token updates; Fusion with $z_i^0$} \\
Semantic head input & Final state $z_i^3$, with supervision at $z_i^1$ and $z_i^2$ \\
\bottomrule
\end{tabularx}
\end{table}

\subsection{Optimization}
\label{app:optimization}

{
Training and evaluation use the same recurrent computation of
$(\gamma_i^t,h_i^t)$ and the same Fusion with $z_i^0$.
During training, segmentation supervision optimizes the shared
predictors and feature-learning modules.
} RGB reconstruction initializes the Gaussian attributes. During segmentation
training, gradients from the point-level loss update scale, rotation,
opacity, and SH coefficients at learning rate $3\times10^{-5}$. Centers and
source indices remain fixed. We randomly initialize the first three Utonia
encoder stages and train the segmentation network with AdamW at learning rate
$10^{-5}$. Cross-entropy and Dice losses supervise the final prediction and
the intermediate AGRF outputs.
{
At evaluation, RGB reconstruction initializes $\bar{\gamma}_i$.
Network weights remain fixed, while Gaussian adaptation and
point-feature fusion remain active.
No segmentation-label gradients are computed.
}

\clearpage
\section{Experimental Settings}
\label{app:evaluation}
\label{app:data}

\subsection{Datasets and Evaluation}

ScanNet v2~\citep{ref35} provides RGB-D observations and point annotations
for 20 semantic classes. We use all 1,201 training scenes and report semantic
mIoU on the 312 validation scenes.
S3DIS~\citep{ref34} contains annotated indoor rooms from six areas and has
13 semantic classes. We hold out Area 5 for evaluation.
KITTI-360~\citep{ref36} provides calibrated images and accumulated
outdoor point clouds.
Semantic segmentation is evaluated with mean intersection over union (mIoU)
on labeled points, reported in percentage points.
Boundary mIoU computes class IoU within a band around ground-truth class
boundaries. Boundary F-score matches predicted and ground-truth boundary
points within a spatial tolerance and takes the harmonic mean of boundary
precision and recall.

\textbf{S3DIS protocol.}
Following the point projection setup of PointGS~\citep{ref2}, we generate
RGB reconstruction views from the colored S3DIS points. All compared
methods train on the same 10 rooms randomly selected outside Area 5 and
are evaluated on Area 5.

\textbf{Input point density.}
We select challenging classes following G2P~\citep{ref1}. Random point
dropout in PointNet++~\citep{ref13} motivates our density test. Before
reconstruction, we shuffle the original point IDs with a fixed random seed
and retain the specified fraction. We fit Gaussians to the retained points
and rebuild their neighborhoods before inference. High, Medium, and Low
retain 75\%, 50\%, and 25\% of the original
points, respectively. All methods use the same retained point IDs, and IoU
is computed on those points. Each score averages IoU over the selected classes.
For ScanNet, these classes are door, window, picture, curtain, refrigerator,
and shower curtain. For S3DIS, they are column, window, door, sofa, bookcase,
board, and clutter. Mean in the S3DIS table averages its three challenging-class
scores. Overall in both indoor tables covers all semantic classes on the full
input.

\textbf{KITTI-360 protocol.}
For KITTI-360, we follow the official 3D train and validation window lists.
We randomly select ten accumulated point-cloud windows from the training list
and evaluate on the labeled validation windows, using their calibrated
perspective RGB images. All compared methods are retrained on the same ten
windows. We compare the full input with 50\% and 75\% point
removal, reconstructing Gaussians for each retained point set.

\subsection{Downstream Instance Segmentation}
\label{app:instance}

For instance segmentation, we add a mask branch parallel to the semantic
head. It predicts query masks from $z_i^3$, with intermediate supervision at
$z_i^1$ and $z_i^2$. We train on the semantic and instance annotations of
ScanNet and S3DIS. The latter uses the same ten training rooms and Area 5
evaluation as semantic segmentation. Hungarian matching pairs queries with
ground-truth instances. The instance loss comprises class cross-entropy,
mask binary cross-entropy and Dice loss over the original points, and
supervision for mask quality, instance centers, and point offsets. This
downstream training also applies semantic cross-entropy, soft-IoU, and a
constraint on Gaussian attribute updates. Ground truth enters matching and
loss computation only. At inference, the branch predicts class labels,
confidence scores, and instance masks on the original points; thresholding
and same-class non-maximum suppression produce the final instances.
We report matched-mask mIoU on the original points. Each unmatched
ground-truth instance receives zero IoU, and all compared methods are
reevaluated with the same metric.

\subsection{Ablation Configurations}
\label{app:diagnostics}

Both ablations use Utonia on S3DIS Area 5. In
Table~\ref{tab:ablation_representation}, the point-only variant uses the
original observations, and direct concatenation adds the paired Gaussian
attributes without JSA. Shuffled pairing retains JSA and permutes the
assignment of Gaussian attributes to points. The full model uses the
original point--Gaussian pairing.

The variants in Table~\ref{tab:ablation_jsa} start with direct
concatenation, then add feature affinity and relative relations. The last
two rows compare support from the center Gaussian with joint support from
both Gaussians.

\begin{table}[!htbp]
\centering
\caption{\textbf{AGRF iteration ablation on S3DIS Area~5.} Scores are percentages.}
\label{tab:agrf_updates}
\small
\setlength{\tabcolsep}{6pt}
\renewcommand{\arraystretch}{1.12}
\begin{tabularx}{0.82\linewidth}{@{}Xrrr@{}}
\toprule
\textbf{AGRF updates} & \textbf{mIoU} & \textbf{Boundary mIoU} & \textbf{Boundary F-score} \\
\midrule
0 & 57.7 & 34.5 & 38.8 \\
2 & 56.3 & 32.3 & 37.9 \\
\rowcolor{mygreen}
\textbf{3 (SIP)} & \textbf{60.8} & \textbf{38.9} & \textbf{41.8} \\
4 & 60.1 & 36.9 & \underline{39.1} \\
5 & \underline{60.3} & \underline{37.1} & 38.2 \\
\bottomrule
\end{tabularx}
\end{table}

\textbf{Point backbone comparison.}
We also evaluate SIP with the first three encoder stages of Utonia, PTv3,
and Stratified Transformer under the S3DIS protocol described above.
Table~\ref{tab:app_backbones} shows 60.8 mIoU with Utonia, compared with
57.3 for PTv3 and 59.6 for Stratified Transformer.

\begin{table}[!htbp]
\centering
\caption{\textbf{Backbone comparison on S3DIS Area 5.} Each model uses its
first three encoder stages.}
\label{tab:app_backbones}
\small
\setlength{\tabcolsep}{8pt}
\renewcommand{\arraystretch}{1.12}
\begin{tabularx}{0.82\linewidth}{@{}Xr@{}}
\toprule
\textbf{Point backbone} & \textbf{mIoU (\%)} \\
\midrule
PTv3~\citep{ref23} & 57.3 \\
\rowcolor{secondpink}
Stratified Transformer~\citep{ref43} & \underline{59.6} \\
\rowcolor{mygreen}
\textbf{Utonia}~\citep{ref6} & \textbf{60.8} \\
\bottomrule
\end{tabularx}
\end{table}

\subsection{Features and Efficiency}
\label{app:feature_visualization}

\textbf{Feature extraction.}
The t-SNE comparison uses features from the same set of ScanNet scenes
(Figure~\ref{fig:efficiency}).
G2P and the decoder-only Chorus checkpoint provide 64-dimensional features
before their semantic classifiers. SIP uses a saved 64-dimensional AGRF
state.
PointGS supplies 32-dimensional contrastive features, PanoGS supplies
512-dimensional features, and InstanceGaussian supplies six-dimensional
instance features. PointGS and PanoGS features are transferred to the query
points by nearest-neighbor association; InstanceGaussian anchors match the
query coordinates.

\textbf{Embedding settings.}
We normalize each feature to unit length and fit t-SNE independently for
each method, using perplexity 30, an automatic learning rate, early
exaggeration 12, and 1,500 iterations with random initialization and seed 0.
Ground-truth labels determine the displayed colors.

\textbf{PCA feature maps and class confusion.}
For ScanNet validation scene \texttt{scene0231\_01}, we use all 1,386
channels of SIP's classifier input, which combines features from multiple
scales. G2P and Chorus (FT) each use 64 channels. All features are taken
before the semantic classifiers (Figure~\ref{fig:pca_scannet}). We fit PCA
independently to each method's unnormalized features on the same 50,000
original point indices, using six components, five power
iterations, and seed 37. The RGB mapping combines components 1--3 and
4--6 with weights 0.6 and 0.4, respectively, with min--max scaling
and a common brightness factor of 1.2.
All columns share the camera and displayed geometry, including removal
of the roof and camera-facing outer wall portions to expose the interior.
The same normal-based shading rule is applied to the PCA colors.
The matrices below the PCA maps use point predictions for the same scene.
They display the 14 classes present in the ground truth, ordered as wall,
floor, cabinet, chair, sofa, table, door, window, picture, counter, desk, refrigerator,
sink, and other furniture on both axes. Each row is normalized over
predictions from all 20 ScanNet classes. Purple diagonal cells show correct
predictions, and pink off-diagonal cells show cross-class errors.

\textbf{Efficiency evaluation.}
All six methods are evaluated on the same set of scenes under the same
inference protocol. Latency is measured in milliseconds per scene and shown
on a logarithmic scale in Figure~\ref{fig:efficiency}.

\clearpage
\section{Qualitative Results}
\label{app:analyses}
\label{app:s3dis_qualitative}

\begin{figure}[!htbp]
\centering
\includegraphics[width=\linewidth]{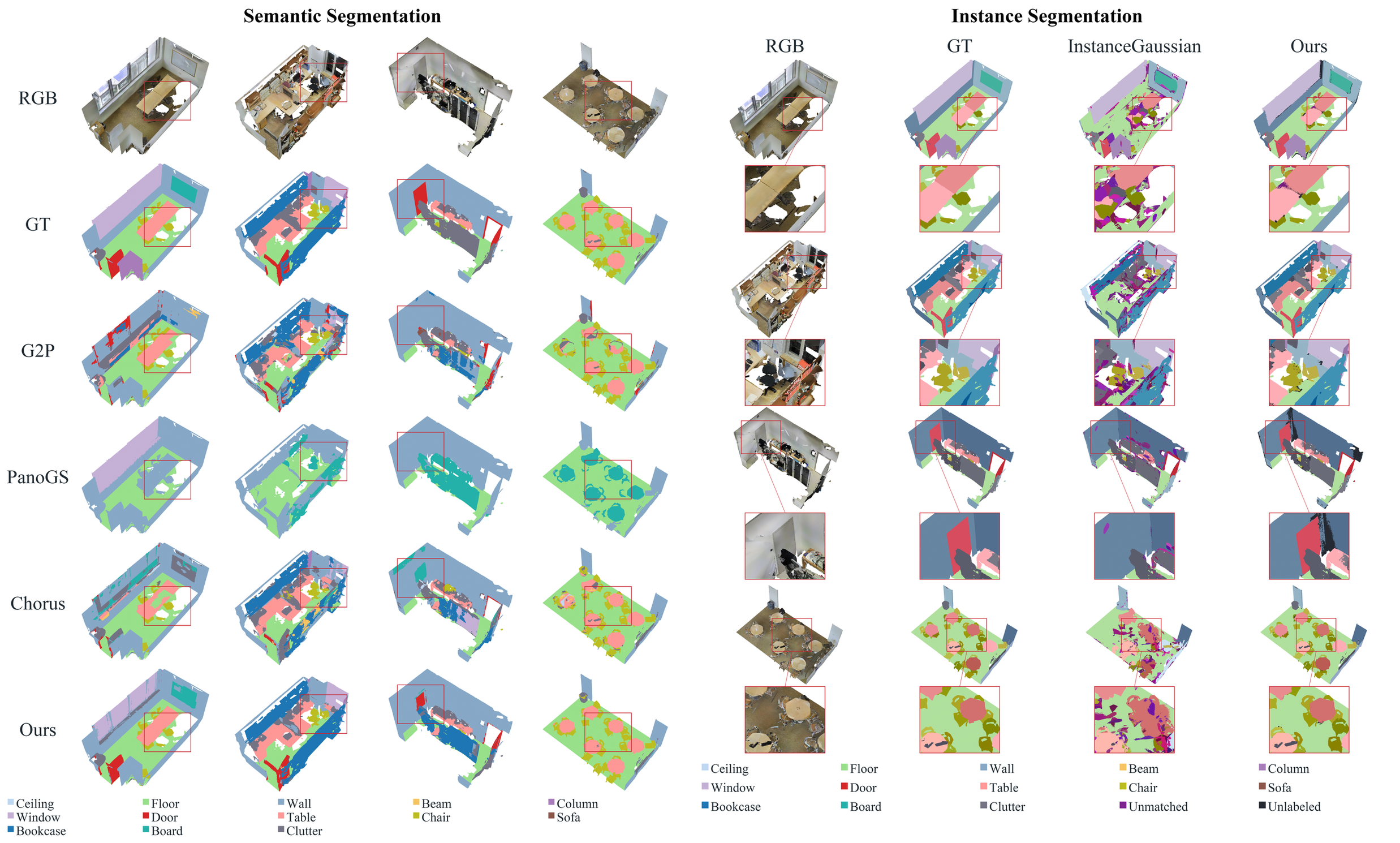}
\caption{\textbf{S3DIS Area 5 qualitative results.} Left: semantic segmentation with scenes arranged by column and methods by row. Right: instance visualization with scenes arranged by row and methods by column. Red boxes highlight comparison regions. The full ScanNet semantic and instance panels appear in Figures~\ref{fig:scannet_semantic_full} and~\ref{fig:scannet_instance}.}
\label{fig:s3dis_qualitative}
\end{figure}

The S3DIS Area 5 examples in Figure~\ref{fig:s3dis_qualitative} compare G2P,
PanoGS, Chorus, and SIP for semantic segmentation, and InstanceGaussian and
SIP for instance segmentation.

\begin{figure}[!htbp]
\centering
\includegraphics[width=\linewidth]{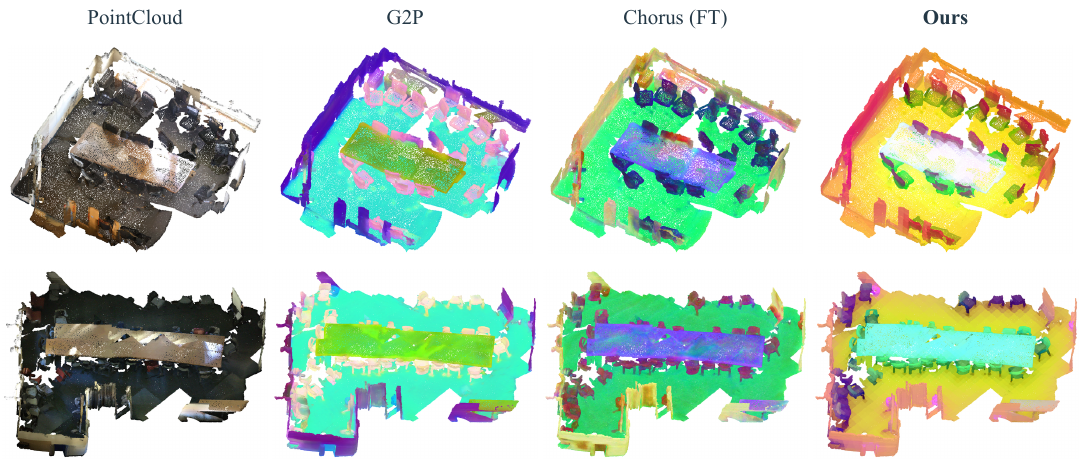}
\caption{\textbf{Additional PCA feature maps on ScanNet.} Top: \texttt{scene0088\_02}. Bottom: \texttt{scene0249\_00}. Columns show the RGB point cloud, G2P, Chorus (FT), and SIP. Each row uses the same geometry and viewpoint for all methods. PCA colors are fitted independently for each method, following Figure~\ref{fig:pca_scannet}.}
\label{fig:pca_scannet_full}
\end{figure}

\textbf{Additional PCA feature maps.}
Two further ScanNet scenes use the settings above
(Figure~\ref{fig:pca_scannet_full}).

\begin{figure}[H]
\centering
\includegraphics[width=\linewidth]{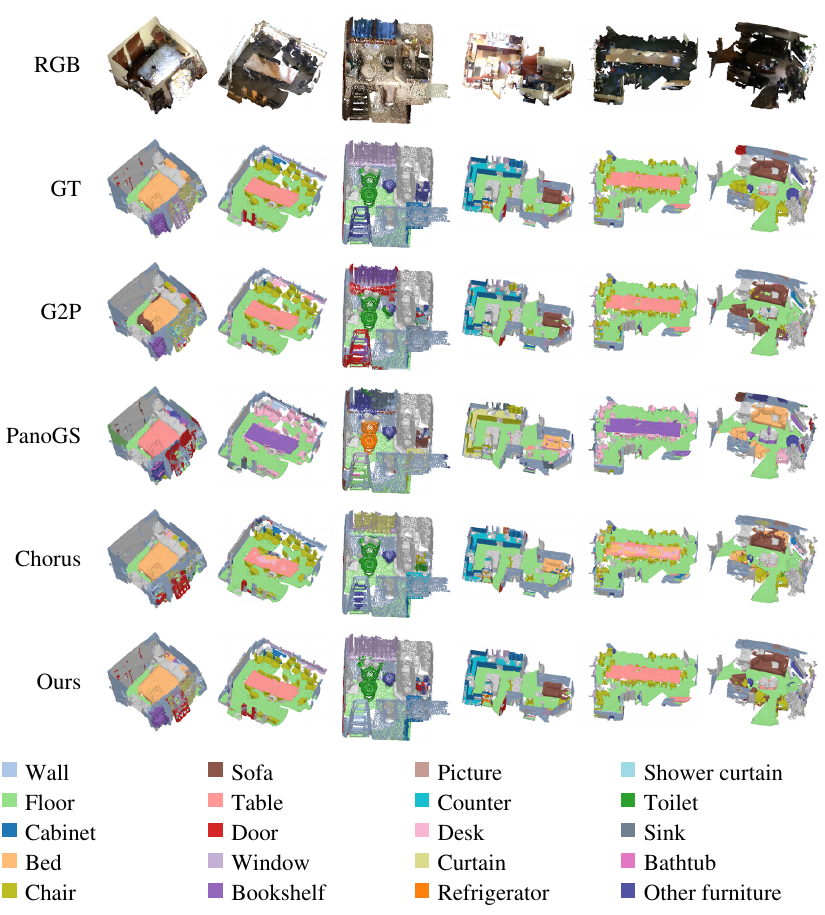}
\caption{\textbf{ScanNet semantic segmentation.} Columns show six scenes; rows show RGB, ground truth, G2P~\citep{ref1}, PanoGS~\citep{ref3}, Chorus~\citep{ref4}, and SIP.}
\label{fig:scannet_semantic_full}
\end{figure}

\begin{figure}[H]
\centering
\includegraphics[width=\linewidth]{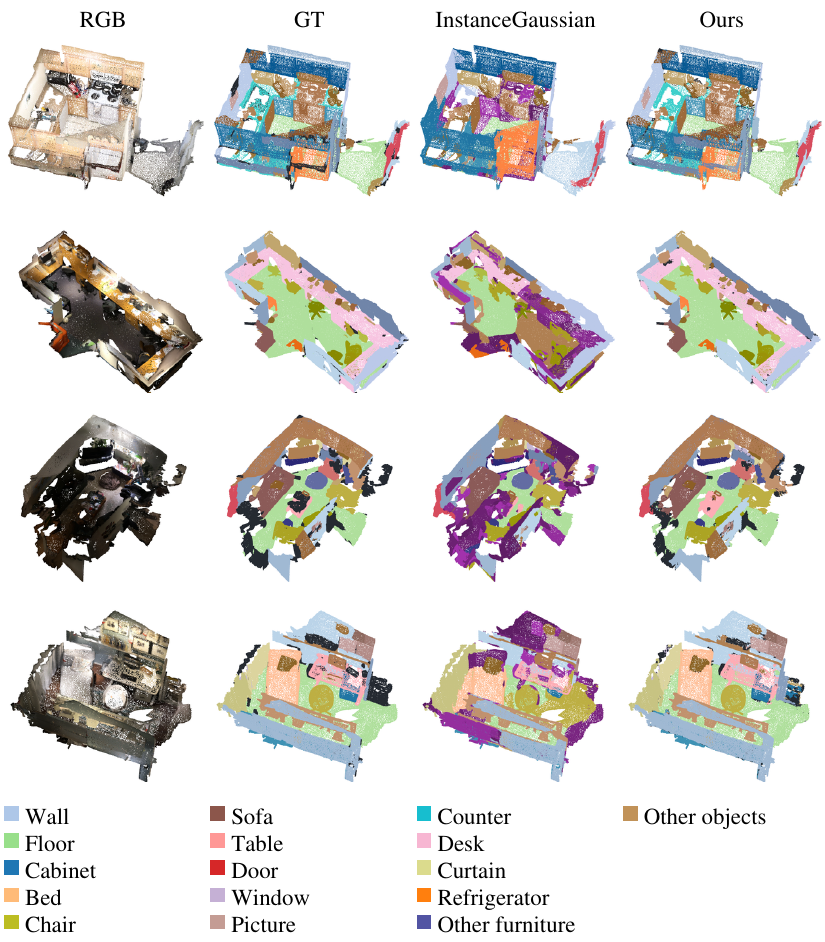}
\caption{\textbf{Instance visualization on ScanNet.} Rows show four scenes; columns show RGB, ground truth, InstanceGaussian~\citep{ref10}, and SIP.}
\label{fig:scannet_instance}
\end{figure}

%% file: sections/08_gaussian_parameters.tex
\FloatBarrier
\clearpage
\section{Gaussian Representations}
\label{app:gaussian_parameters}

\subsection{Method Comparison}
\label{app:gaussian_representation_comparison}

\begin{table}[H]
\centering
\caption{\textbf{Comparison of Gaussian representations.} Aligned reconstruction
preserves point centers and indices. RGB~$\Sigma$ denotes covariance fitted to RGB,
and $d_F$ is the feature dimension.}
\label{tab:app_gaussian_methods}
\small
\setlength{\tabcolsep}{3pt}
\renewcommand{\arraystretch}{1.12}
\begin{tabularx}{\linewidth}{lccc>{\raggedright\arraybackslash}X>{\centering\arraybackslash}p{.17\linewidth}}
\toprule
\textbf{Method} & \textbf{Aligned recon.} & \textbf{RGB}~$\boldsymbol\Sigma$ & \textbf{2D prior} & \textbf{3D mechanism} & $\boldsymbol{d_F}$ \\
\midrule
Mesh-aligned 3DGS & - & \textcolor{green}{\Checkmark} & - & Mesh constraint & - \\
CDSeg (Mode I) & \textcolor{green}{\Checkmark} & \textcolor{red}{\XSolidBrush} & \textcolor{green}{\Checkmark} & Visibility voting & - \\
SAGA & \textcolor{red}{\XSolidBrush} & \textcolor{green}{\Checkmark} & \textcolor{green}{\Checkmark} & Scale-gated affinity & 32 \\
PointGS & \textcolor{red}{\XSolidBrush} & \textcolor{green}{\Checkmark} & \textcolor{green}{\Checkmark} & ICP + 1NN & 32 \\
PanoGS & \textcolor{red}{\XSolidBrush} & \textcolor{green}{\Checkmark} & \textcolor{green}{\Checkmark} & Tri-plane regression & 512 \\
InstanceGaussian & \textcolor{red}{\XSolidBrush} & \textcolor{green}{\Checkmark} & \textcolor{green}{\Checkmark} & Joint optimization & 6 \\
Chorus & \textcolor{red}{\XSolidBrush} & \textcolor{green}{\Checkmark} & \textcolor{green}{\Checkmark} & Multi-teacher & 1,232 \\
G2P & \textcolor{red}{\XSolidBrush} & \textcolor{green}{\Checkmark} & \textcolor{red}{\XSolidBrush} & Mahalanobis & 512 / 64 \\
\midrule
\rowcolor{mygreen}
\textbf{Ours} & \textcolor{green}{\Checkmark} & \textcolor{green}{\Checkmark} & \textcolor{red}{\XSolidBrush} & \textbf{JSA + AGRF} & \textbf{1,386} \\
\bottomrule
\end{tabularx}
\end{table}

Feature dimensions refer to the representations used by each method.
We report teacher and student features for G2P~\citep{ref1}, contrastive features for
PointGS~\citep{ref2}, decoder features for PanoGS~\citep{ref3}, instance
features for InstanceGaussian~\citep{ref10}, and the multiscale encoder
output for Chorus~\citep{ref4}.

\subsection{Parameters}
\label{app:gaussian_correspondence_audit}

Table~\ref{tab:app_gaussian_parameters} compares the Gaussian representations
for $N_P=170{,}685$ input points in ScanNet \texttt{scene0088\_02}. G2P and
Chorus share a reconstruction. We register the PointGS reconstruction to the
input point cloud before measuring distances.

\begin{table}[H]
\centering
\caption{\textbf{Gaussian parameters and point correspondence.}
$d_{\rm NN}$ is the distance from a point to its nearest Gaussian center.
T, MT, and D denote transferred, multi-teacher, and direct context.}
\label{tab:app_gaussian_parameters}
\small
\setlength{\tabcolsep}{3pt}
\renewcommand{\arraystretch}{1.12}
\begin{tabularx}{\linewidth}{lrrcc*{2}{>{\centering\arraybackslash}X}*{2}{>{\raggedleft\arraybackslash}p{.10\linewidth}}}
\toprule
\textbf{Method} & $\boldsymbol{N_G}$ & $\boldsymbol{N_G/N_P}$ & \multicolumn{2}{c}{\textbf{Geometry}} & \multicolumn{2}{c}{\textbf{Features}} & \multicolumn{2}{c}{\boldmath$d_{\rm NN}$ \textbf{(cm)}} \\
\cmidrule(lr){4-5}\cmidrule(lr){6-7}\cmidrule(lr){8-9}
 & & & $\boldsymbol\mu$ & $\boldsymbol\Sigma$ & $\boldsymbol{F_{\rm ctx}}$ & $\boldsymbol{F_{\rm enc}}$ & \textbf{Median} & \textbf{P95} \\
\midrule
G2P & 693,201 & 4.06 & 3D & $3\!\times\!3$ & $7_{\rm T}$ & 64 & 1.38 & 2.95 \\
Chorus & 693,201 & 4.06 & 3D & $3\!\times\!3$ & $1{,}152_{\rm MT}$ & 64 & 1.38 & 2.95 \\
PointGS & 681,446 & 3.99 & 3D & $3\!\times\!3$ & masks & 32 & 1.40 & 2.98 \\
\midrule
\rowcolor{mygreen}
\textbf{Ours} & \textbf{170,685} & \textbf{1.00} & \textbf{3D} & $\boldsymbol{3\!\times\!3}$ & $\boldsymbol{13}_{\rm D}$ & \textbf{1,386} & \textbf{0.00} & \textbf{0.00} \\
\bottomrule
\end{tabularx}
\end{table}

Chorus uses 11 input attributes and point coordinates. The reported language
targets (1,152 dimensions) and classifier features (64 dimensions) are from
separate runs.

%% file: sections/09_visual_evidence.tex
\FloatBarrier
\clearpage
\section{Visualizations}
\label{app:q4_visual_evidence}

\subsection{Representation Stages}
\label{app:q4_rendering_context}
\begin{figure}[H]
\centering
\includegraphics[width=\linewidth]{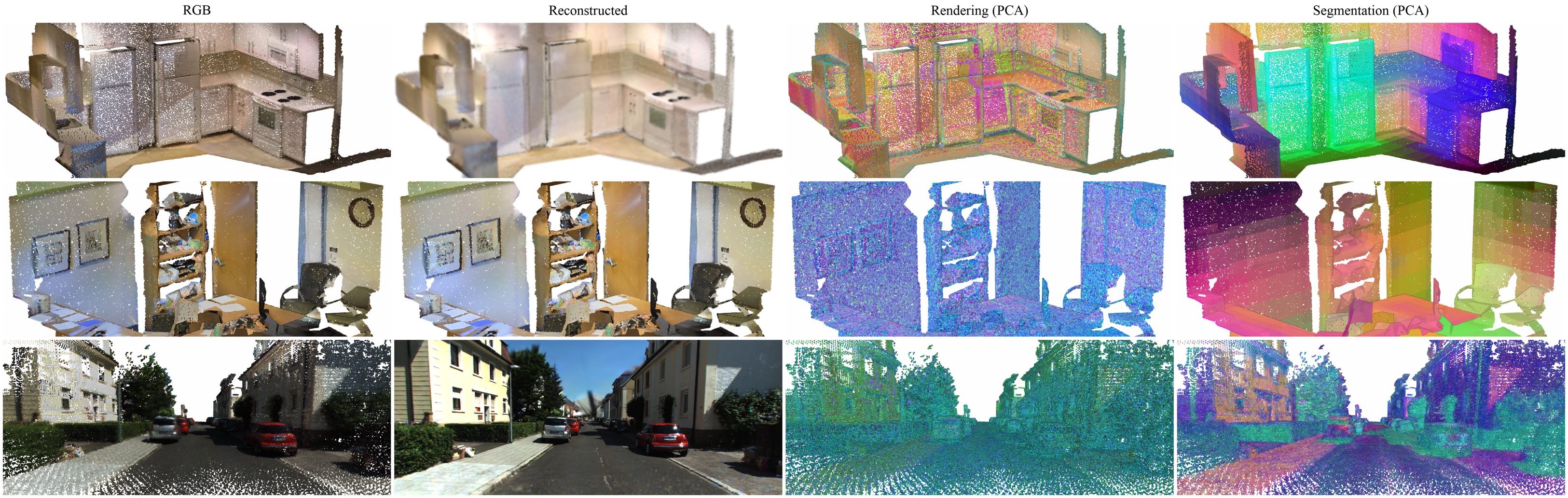}
\caption{\textbf{Representation stages.} Columns show source RGB, Gaussian RGB
renders, and PCA of Gaussian context before encoding and point features before
classification. Rows show ScanNet, S3DIS, and KITTI-360.}
\label{fig:app_reconstruction_stages}
\end{figure}

The S3DIS scene uses RGB views projected from the input points. ScanNet and
KITTI-360 use captured views. The Gaussian context has 13 channels. The
indoor classifier receives 1,386 channels, and the outdoor classifier
combines base logits with a 96-dimensional residual feature.
We fit PCA separately to the two feature representations.

\subsection{Segmentation}
\label{app:q4_point_predictions}
\begin{figure}[H]
\centering
\includegraphics[width=\linewidth]{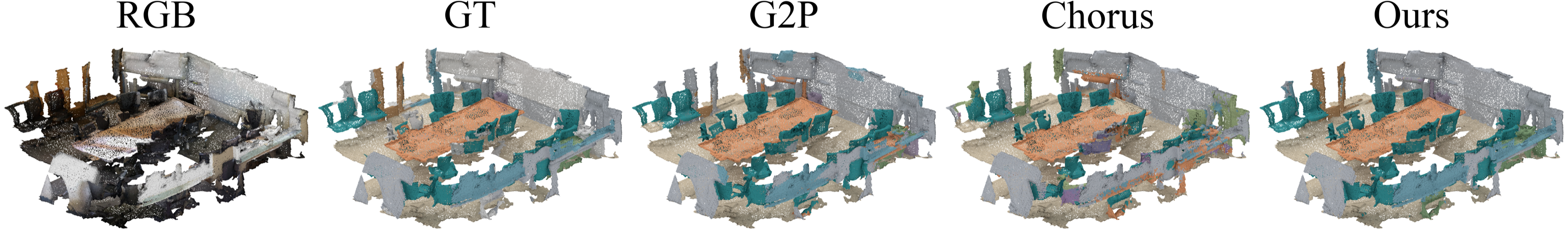}
\caption{\textbf{Point cloud segmentation.} Mitsuba views of RGB, ground truth,
and predictions from G2P, Chorus, and SIP.}
\label{fig:app_pointcloud_predictions}
\end{figure}

\clearpage
\subsection{Gaussian Ellipsoids}
\label{app:q4_ellipsoids}
\begin{figure}[H]
\centering
\includegraphics[width=\linewidth]{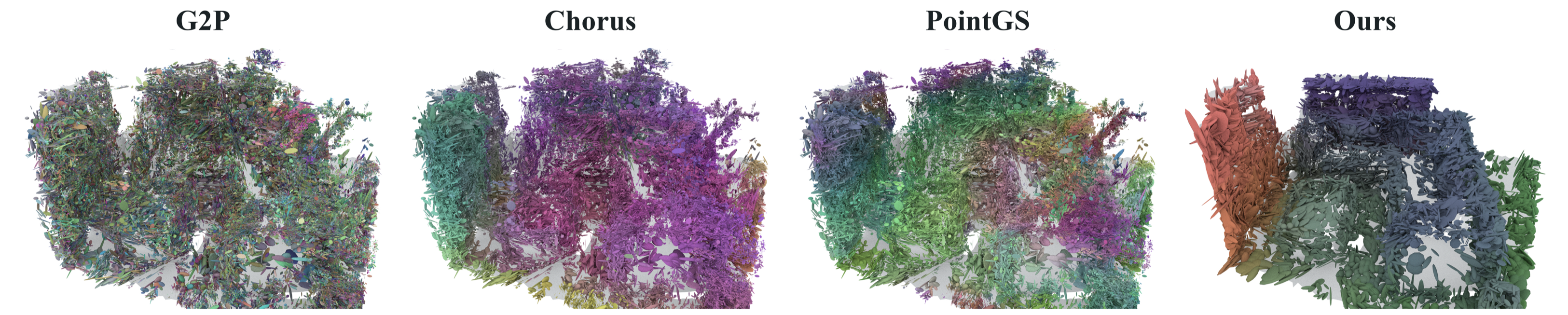}
\caption{\textbf{Gaussian ellipsoids.} Matched views of $1\sigma$ covariance
ellipsoids for G2P, Chorus, PointGS, and SIP. Colors show independent PCA
projections.}
\label{fig:app_q4_gaussian_ellipsoids}
\end{figure}

\subsection{RGB Rendering and SAM Masks}
\label{app:q4_rgb_sam}
\begin{figure}[H]
\centering
\includegraphics[width=\linewidth]{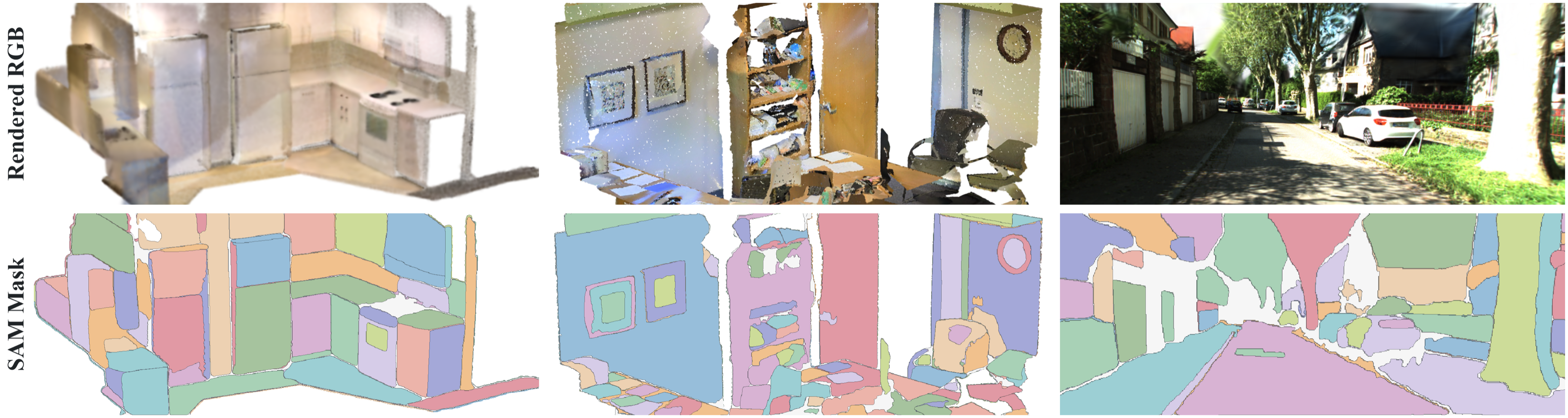}
\caption{\textbf{Gaussian RGB renders and their SAM masks~\citep{kirillov2023segment}.}}
\label{fig:app_q4_rgb_sam}
\end{figure}

\clearpage
\subsection{Open-Vocabulary Queries}
\label{app:q4_open_vocabulary}
\begin{figure}[H]
\centering
\includegraphics[width=\linewidth]{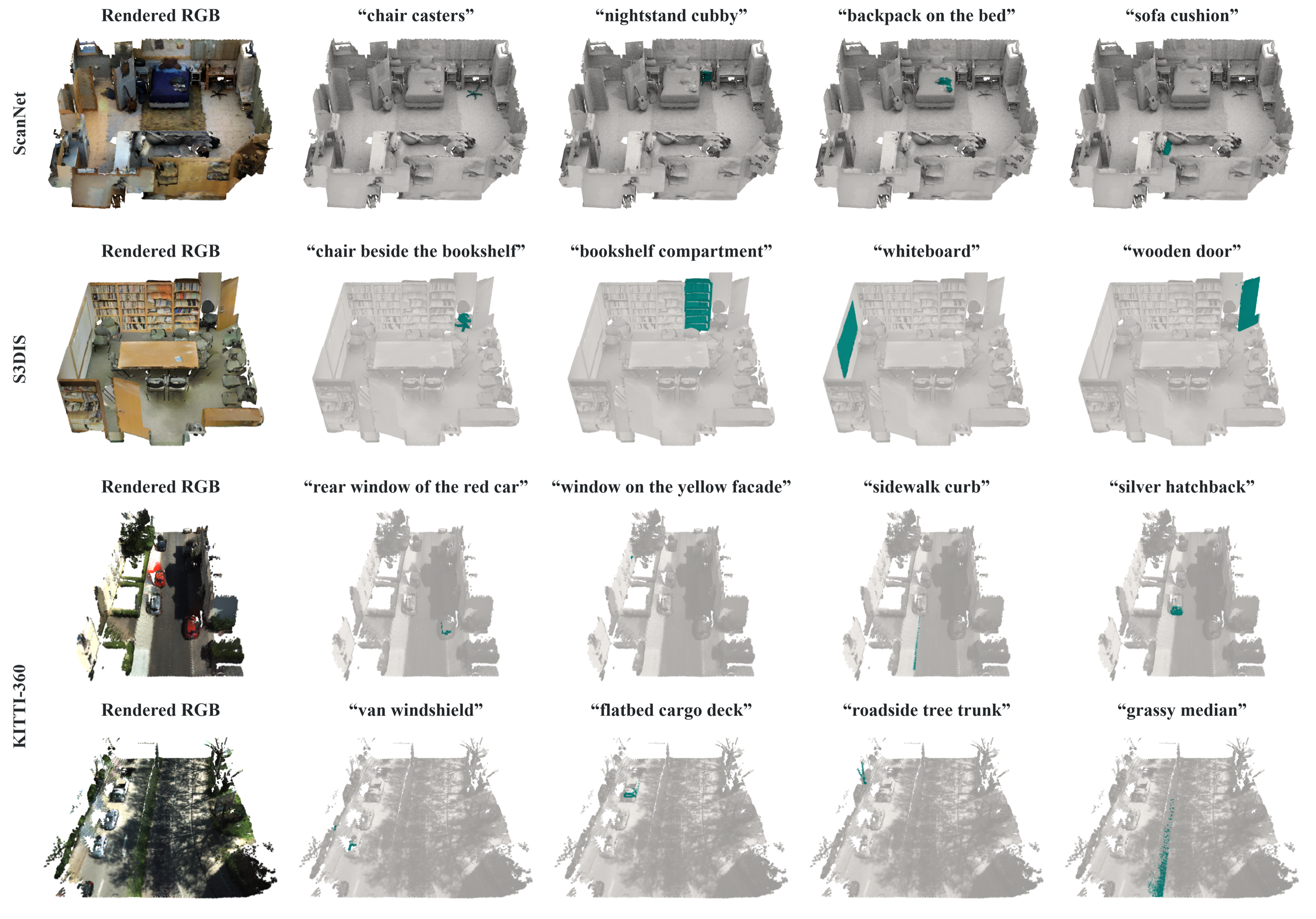}
\caption{\textbf{Open-vocabulary queries on reconstructed scenes.}
Teal marks regions selected by OpenCLIP~\citep{cherti2023scaling} from SAM proposals.}
\label{fig:app_q4_open_vocabulary}
\end{figure}

%% file: sections/10_reconstruction_time.tex
\section{Gaussian Reconstruction Cost}
\label{app:reconstruction_time}

Table~\ref{tab:gaussian_reconstruction_time} reports reconstruction time per
scene for the methods in Table~\ref{tab:gaussian_comparison}. SIP has the
shortest measured reconstruction time on each dataset. Figure~\ref{fig:efficiency}
reports segmentation inference latency.

\begin{table}[H]
\centering
\begin{minipage}{.82\linewidth}
\caption{\textbf{Per-scene Gaussian reconstruction time.}
Dashes mark unavailable timings.}
\label{tab:gaussian_reconstruction_time}
\small
\setlength{\tabcolsep}{6pt}
\renewcommand{\arraystretch}{1.12}
\begin{tabularx}{\linewidth}{p{.29\linewidth}*{3}{>{\raggedleft\arraybackslash}X}}
\toprule
\textbf{Method} & \multicolumn{3}{c}{\textbf{Reconstruction time} (s/scene)} \\
\cmidrule(lr){2-4}
 & \textbf{ScanNet} & \textbf{S3DIS} & \textbf{KITTI-360} \\
\midrule
PanoGS & 418.3 & 574.7 & - \\
InstanceGaussian & 287.5 & 361.1 & - \\
Chorus & \second{144.9} & 189.4 & \second{364.2} \\
PointGS & 377.5 & \second{137.2} & - \\
G2P & 220.6 & 164.8 & 378.5 \\
\midrule
\rowcolor{mygreen}
\textbf{Ours} & \textbf{48.2} & \textbf{54.0} & \textbf{182.8} \\
\bottomrule
\end{tabularx}
\end{minipage}
\end{table}

\clearpage
\subsection{Million-Point Reconstruction}
\label{app:million_point_reconstruction}

Table~\ref{tab:million_point_reconstruction} compares SIP and Free 3DGS with
the same initial points, RGB views, and SH schedule. We use ScanNet
\texttt{scene0335\_01} with 23 views at $324\times242$, S3DIS Area~2 office~14
with 70 views at $640\times640$, and KITTI-360 drive~0009 (frames 5200--5247)
with 21 views at $1408\times376$. Both methods run for 10,000 iterations on an
RTX~4090. Time includes loading, initialization, and RGB fitting. We report
peak PyTorch CUDA allocation. Free 3DGS optimizes centers and allows
densification and pruning.

\begin{table}[H]
\centering
\caption{\textbf{Reconstruction time and peak memory for million-point scenes.}
Reductions are relative to Free 3DGS.}
\label{tab:million_point_reconstruction}
\small
\setlength{\tabcolsep}{3pt}
\renewcommand{\arraystretch}{1.12}
\begin{tabularx}{\linewidth}{Xr*{6}{>{\raggedleft\arraybackslash}p{.105\linewidth}}}
\toprule
\textbf{Dataset} & \textbf{Input points}
 & \multicolumn{3}{c}{\textbf{Time (s)}}
 & \multicolumn{3}{c}{\textbf{Peak memory (GiB)}} \\
\cmidrule(lr){3-5}\cmidrule(lr){6-8}
 & & \textbf{SIP} & Free 3DGS & Reduction
 & \textbf{SIP} & Free 3DGS & Reduction \\
\midrule
ScanNet & 1,000,000 & \cellcolor{mygreen}\textbf{104.0} & 264.0 & 60.6\%
 & \cellcolor{mygreen}\textbf{1.35} & 4.21 & 68.0\% \\
S3DIS & 1,000,000 & \cellcolor{mygreen}\textbf{146.8} & 175.3 & 16.3\%
 & \cellcolor{mygreen}\textbf{1.76} & 2.00 & 12.2\% \\
KITTI-360 & 1,046,452 & \cellcolor{mygreen}\textbf{199.7} & 305.3 & 34.6\%
 & \cellcolor{mygreen}\textbf{1.67} & 2.89 & 42.3\% \\
\bottomrule
\end{tabularx}
\end{table}

Across the three matched scenes, SIP reduces reconstruction time by
16.3--60.6\% and peak CUDA allocation by 12.2--68.0\% relative to Free 3DGS.
With the S3DIS views fixed and degree-3 SH enabled, 500 SIP fitting
iterations take 3.4, 4.9, and 7.6~s for 250,000, 500,000, and 1,000,000 input
points, respectively. Peak CUDA allocation is 0.74, 1.08, and 1.75~GiB.

%% file: sections/11_attribute_shuffling.tex
\section{Gaussian Attribute Shuffling}
\label{app:attribute_shuffling}

We test sensitivity to point pairing on S3DIS Area~5 by permuting Gaussian
covariance $\Sigma$ and appearance $a^G$ across points, separately and
together.

\begin{table}[H]
\centering
\begin{minipage}{.82\linewidth}
\caption{\textbf{Effect of Gaussian attribute shuffling on S3DIS Area~5.}
$\Delta$ measures the mIoU change from the original pairing.}
\label{tab:attribute_shuffling}
\small
\setlength{\tabcolsep}{6pt}
\renewcommand{\arraystretch}{1.12}
\begin{tabularx}{\linewidth}{X*{2}{>{\raggedleft\arraybackslash}p{.19\linewidth}}}
\toprule
\textbf{Shuffled attributes} & \textbf{mIoU (\%)} & $\boldsymbol{\Delta}$ \textbf{(pp)} \\
\midrule
\rowcolor{mygreen}
\textbf{Original pairing} & \textbf{60.8} & \textbf{0.0} \\
$\Sigma$ & \second{59.7} & $-1.1$ \\
$a^G$ & 58.3 & $-2.5$ \\
$\Sigma + a^G$ & 59.6 & $-1.2$ \\
\bottomrule
\end{tabularx}
\end{minipage}
\end{table}

Shuffling appearance alone reduces mIoU by 2.5 points, versus 1.1 for
covariance alone. The 1.2-point drop from shuffling both is smaller than
the sum of the individual drops and the 4.2-point drop from shuffling the
full point--Gaussian pairing (Table~\ref{tab:ablation_representation}).